\documentclass{article}
\usepackage{iclr2027_conference,times}

\usepackage{graphicx}
\usepackage{amsmath}
\usepackage{amssymb}
\usepackage{booktabs}
\usepackage{array}
\usepackage{tabularx,xcolor,colortbl}
\usepackage{hyperref}
\usepackage{url}
\usepackage{enumitem}

\title{Where to Stand for Manipulation: \\
Affordance Prediction and Feasibility-Guided Standing Refinement for Last-Meter Mobile Manipulation}

\author{%
Zehao Wu$^{1}$, Shoubin Chen$^{1,}$\thanks{Corresponding author.}\phantom{$^*$}, Xiandong Wu$^{1}$, Kai Zhang$^{1}$, Qingquan Li$^{1,2}$ \\[4pt]
\small $^{1}$Guangdong Laboratory of Artificial Intelligence and Digital Economy (SZ) \\
\small \phantom{$^{1}$}and Shenzhen University, Shenzhen, China \\
\small $^{2}$Guangdong Key Laboratory of Urban Informatics, Shenzhen University, Shenzhen, China \\[3pt]
\footnotesize \texttt{2410815009@mails.szu.edu.cn, shoubin.chen@whu.edu.cn,} \\
\footnotesize \texttt{wuxiandong@gml.ac.cn, kaizhangpostbox@hotmail.com, liqq@szu.edu.cn}
}

\iclrfinalcopy % Uncomment only for the camera-ready version.

\begin{document}

\maketitle
\begin{abstract}
Last-meter mobile manipulation requires a robot not only to navigate toward a task-relevant object, but also to terminate at a standing pose that enables successful downstream manipulation. However, existing navigation objectives primarily guide the robot to the target vicinity, without explicitly accounting for whether the resulting standing pose is feasible for the subsequent manipulation. 
We propose StandReady, which predicts manipulation-ready standing affordances from a single egocentric observation and a task instruction. 
To incorporate downstream manipulation feasibility, StandReady introduces manipulation-feasibility-guided standing refinement, which evaluates candidate standing poses using reference end-effector trajectories during training and uses the resulting trajectory-level rewards to refine affordance supervision. 
Experiments on the RoboCasa benchmark demonstrate that StandReady selects more manipulation-ready terminal poses and consistently improves downstream manipulation success over existing baselines. Ablation studies confirm that both feasibility-guided refinement and the trajectory-level reward design contribute to the performance gains.
Overall, StandReady bridges the gap between navigation-oriented terminal-pose selection and the requirements of downstream manipulation.
\end{abstract}

\section{Introduction}
% \textcolor{red}{Mobile manipulation requires a robot to complete a sequence of perception, navigation, and manipulation in complex indoor environments.} 
Mobile manipulation tasks require robots to perform a sequential pipeline of perception, navigation, and manipulation operations in complex indoor environments. Recent advances have enabled robots to identify task-relevant objects from high-level instructions and navigate to their vicinity~\cite{pmlr-v229-yenamandra23a,yokoyama2024vlfm,zhang2024navid,pmlr-v100-li20a,pmlr-v164-wong22a,pmlr-v164-sun22a,Uppal_2024_CVPR,Ehsani_2024_CVPR}. However, reaching the interaction area does not by itself ensure successful manipulation, because the robot’s terminal mobile-base pose, which we refer to as its standing pose, defines the initial spatial conditions for arm execution. 
% Selecting an appropriate standing pose is therefore a central problem in last-meter mobile manipulation.
Selecting a manipulation-ready standing pose is therefore essential for reliable last-meter mobile manipulation.

\begin{figure}[!t]
    \centering
    \includegraphics[width=1.0\linewidth]{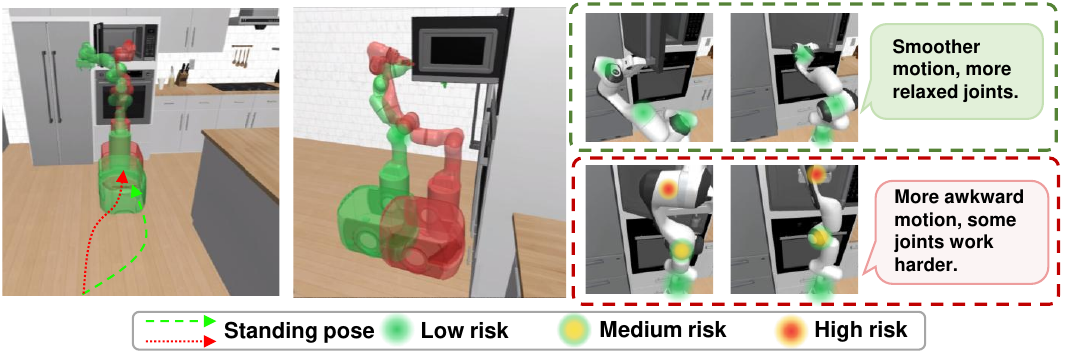}
    \caption{Terminal standing pose selection before downstream manipulation. After standing affordance prediction and navigation, both terminal standing poses reach the target vicinity, while the green standing pose yields smoother motion and lower trajectory-level risk.
    }
    \label{fig:1_example}
\end{figure}

The terminal standing pose is both the endpoint of base motion and the starting condition for downstream manipulation.
The robot's standing pose simultaneously affects the target's visual appearance, the relative configuration between the object and the robot's manipulation workspace, the spatial relationship between the base and surrounding obstacles, and the execution of subsequent manipulation motions~\cite{ZHANG2024104644,PreGraspApproaching,Reuleaux2017,Zhang2023BPO,Shao2024MoMaPos}. A standing location may satisfy conventional navigation requirements, such as being sufficiently close to the target, maintaining target visibility, and allowing safe base placement, yet still lead to unfavorable conditions for manipulation execution. 
As shown in Fig.~\ref{fig:1_example}, two navigation-valid terminal standings for the same downstream task can therefore lead to substantially different manipulation conditions. 
% A valid last-meter goal should thus satisfy not only navigation feasibility, but also manipulation readiness.
Navigation validity alone is therefore insufficient: a terminal standing pose must also support the downstream manipulation motion.

Recent studies have recognized the importance of terminal standing poses in mobile manipulation and have explored standing quality from different perspectives. Some approaches learn standing affordances from manipulation success outcomes~\cite{MoMaKitchen}, while others seek viewpoints or base poses that are more compatible with existing manipulation policies~\cite{yang2025mobi}. Other methods incorporate task semantics, target distance, obstacle layouts, or robot models to select feasible standing candidates~\cite{lin2026affordance,ZHANG2024104644,PreGraspApproaching,pmlr-v229-rosen23a,pmlr-v305-wu25c}. 
These efforts show that terminal standing selection should go beyond navigation-valid positioning and account for the manipulation process that follows.
% However, how to convert the manipulation-oriented quality of a standing pose into learnable supervision for direct prediction from a single observation remains underexplored.
However, existing approaches do not fully address how embodiment-aware feasibility evaluated over a complete manipulation trajectory can be converted into supervision for direct standing-affordance prediction from a single egocentric observation. The underlying difficulty is that endpoint- or outcome-level signals may overlook poor intermediate configurations along the manipulation motion. Our key insight is that trajectory-level manipulation feasibility can be transferred from offline candidate evaluation into supervision for a direct standing-affordance predictor.

To realize this insight, we propose StandReady, which formulates last-meter standing selection as task-conditioned affordance prediction from a single egocentric RGB-D observation and a manipulation instruction. StandReady is trained in two stages to capture both task relevance and downstream manipulation readiness. The first stage learns standing affordances from VLM-generated targets, providing visual-semantic priors over plausible standing regions. The second stage introduces manipulation-feasibility-guided standing refinement to incorporate downstream execution conditions into affordance learning. Instead of repeatedly executing the downstream policy to evaluate candidate poses, StandReady reuses offline manipulation trajectories to construct trajectory-level feasibility supervision during training. It thereby incorporates downstream manipulation feasibility into standing prediction while retaining single-forward inference at deployment.

Finally, we evaluate StandReady in simulation and on a physical mobile manipulator. Simulation results demonstrate improved downstream manipulation success, and real-world experiments further validate physical transfer through downstream policy execution and task-completion evaluation across six household tasks.

The main contributions of this paper are summarized as follows:
\begin{itemize}[leftmargin=1.2em, itemsep=2pt, topsep=2pt]
    \item We propose StandReady, a last-meter mobile manipulation framework that predicts standing affordances from a single-frame egocentric observation and a manipulation instruction, enabling feasibility-guided standing selection that provides a suitable initial execution condition for the subsequent manipulation process.

    \item We introduce manipulation-feasibility-guided standing refinement, which converts feasibility evaluated over complete reference end-effector trajectories into progressively refined affordance supervision using fixed offline manipulation assets.

    % \item We evaluate StandReady on five RoboCasa atomic manipulation tasks, demonstrating improved downstream task success over representative baselines and validating the proposed refinement through ablation studies.
    \item We evaluate StandReady on 25 RoboCasa365 tasks across three robot embodiments and two VLA policies, with additional cross-simulator experiments in ManiSkill3 and trials on a physical mobile manipulator, demonstrating improved downstream task success over representative baselines and validating the proposed refinement through ablation studies.
\end{itemize}

\section{Related Work}
\paragraph{Mobile Manipulation.} Mobile-manipulation systems coordinate perception, navigation, and arm control to complete object-interaction tasks in complex indoor environments. HomeRobot and OK-Robot combine semantic perception, object search, navigation, and manipulation for open-vocabulary household tasks~\cite{pmlr-v229-yenamandra23a,liu2024okrobot}, while Skill Transformer learns skill selection and whole-body control within a unified policy~\cite{SkillTransformer}. LeLaN further studies language-guided last-mile navigation for precise approach to visible target objects~\cite{pmlr-v270-hirose25b}. These methods advance open-world task execution and target approach, but terminal standing quality is generally implicit in navigation or policy execution rather than explicitly predicted according to downstream manipulation requirements.

\paragraph{Manipulation-Aware Standing Pose Selection.}
More closely related methods evaluate base or standing poses according to their suitability for manipulation. 
MoMa-Kitchen derives floor-level standing affordances from sampled manipulation outcomes, and its NavAff model predicts manipulation-ready regions from egocentric observations~\cite{MoMaKitchen}. Mobi-$\pi$ searches for base poses whose observations are compatible with a trained manipulation policy while satisfying visibility and collision constraints~\cite{yang2025mobi}. Semantic-geometric approaches combine task affordances, interaction directions, preferred distances, and collision-aware sampling to generate feasible base positions~\cite{lin2026affordance}. Motion-aware approaches further incorporate robot execution constraints through learned pre-grasp approaching behaviors or planning over base placements and arm paths~\cite{PreGraspApproaching,ZHANG2024104644,Reuleaux2017,Zhang2023BPO,Shao2024MoMaPos,pmlr-v229-rosen23a,pmlr-v305-wu25c}. 
These methods define standing quality through manipulation outcomes, policy compatibility, semantic-geometric constraints, or explicit motion reasoning. 
However, these objectives mainly provide outcome-level, endpoint-level, or search-time signals, rather than converting trajectory-level manipulation feasibility into supervision for direct standing affordance prediction.
A standing pose may satisfy visibility, collision-free base placement, or endpoint reachability while still inducing unfavorable intermediate arm motions.
StandReady addresses this gap by using offline trajectory-level manipulation feasibility evaluation to supervise a direct standing affordance predictor.

\section{Method}

\subsection{Overview}

\paragraph{Task Formulation.}
We formulate last-meter mobile manipulation as a standing prediction problem before executing a fixed downstream manipulation policy. Given a single egocentric RGB-D observation $o$ captured before last-meter approach and a manipulation instruction $\tau$, the robot selects a terminal mobile-base pose $a\in SE(2)$, referred to as a \emph{standing pose}. Once the robot arrives at $a$, the mobile base locks and remains strictly stationary during downstream arm execution, restricting execution to the arm rather than coordinated whole-body motion.

Given a prescribed arm configuration $q_{0}$ at the navigation-to-manipulation handoff, executing the fixed manipulation policy $\pi$ from different standings induces different robot--task spatial configurations and downstream execution conditions. The desired standing can therefore be written as
\begin{equation}
    a^{*}=\arg\max_{a\in SE(2)}\mathcal{J}(\pi \mid o,\tau,a,q_{0}),
    \label{eq:formulation}
\end{equation}
where $\mathcal{J}(\pi \mid o,\tau,a,q_{0})$ denotes the expected downstream manipulation performance when policy $\pi$ is executed from standing $a$. Directly estimating $\mathcal{J}$ for every candidate would require repeatedly executing the downstream policy. 
We therefore use a training-time surrogate that measures whether a reference manipulation motion remains reachable and well-conditioned, while also remaining compatible with the local base geometry. 
The reference trajectory is associated with the instructed task, so refinement is task- and robot-specific to the extent that the downstream manipulation assets are task- and robot-specific.

\begin{figure}[!t]
    \centering
    \includegraphics[width=1.0\linewidth]{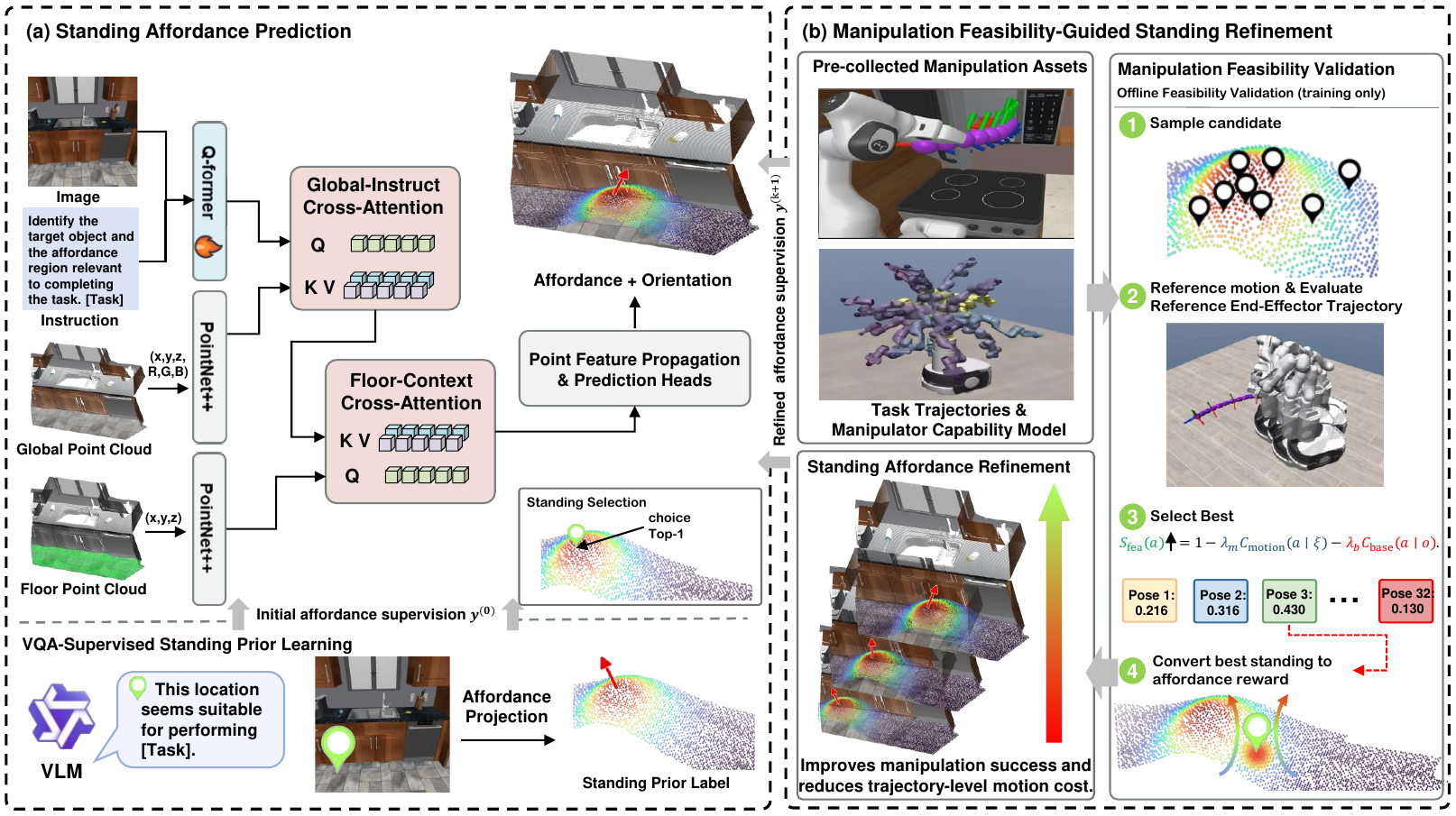}
    \caption{Overview of StandReady. 
    (a) Standing Affordance Prediction learns standing affordances and orientations from RGB-D observations and instructions, with VQA-supervised standing priors providing task-relevant supervision. 
    (b) Manipulation-Feasibility-Guided Standing Refinement uses Manipulation Feasibility Validation with reference end-effector trajectories to refine affordance supervision during training, without introducing additional test-time optimization.}
    \label{fig:method}
\end{figure}

\paragraph{Framework.} StandReady learns task-conditioned standing affordances from VLM-generated priors, then refines them based on manipulation feasibility. At each refinement round, the current predictor proposes candidate standings, Manipulation Feasibility Validation scores them offline, and the resulting rewards update affordance supervision for fine-tuning. Offline manipulation assets remain fixed, while candidate standings and supervision update with the predictor. The evaluator is used only during training; deployment requires a single forward pass.

\subsection{Standing Affordance Prediction}
% StandReady uses a standing affordance predictor to estimate task-conditioned standing affordance and orientation over observed floor locations.
% Given an egocentric RGB-D observation $o$ and a manipulation instruction $\tau$, the predictor produces each observed floor location $p$ a standing-affordance score $s(p)\in[0,1]$ and a corresponding base yaw $\theta(p)\in[-\pi,\pi)$.
% The affordance score measures how suitable a floor location is as a terminal standing location for the instructed manipulation task.

% To produce these predictions, StandReady combines instruction-conditioned visual features with point-cloud geometry.
% The Q-Former module from InstructBLIP~\cite{NEURIPS2023_9a6a435e} extracts visual features conditioned on the manipulation instruction, while PointNet++~\cite{NIPS2017_d8bf84be}, following the point-cloud encoding design of NavAff in MoMa-Kitchen~\cite{MoMaKitchen}, encodes both the global scene point cloud and the observed floor point cloud.
% The predictor then fuses these visual-language and geometric features in stages, as shown in Fig.~\ref{fig:method}(a).
Given observed floor points $\mathbf{P}_f=\{p_i\}_{i=1}^{M}$ with $p_i=(x_i,y_i)$, the predictor outputs
\begin{equation}
    f_{\phi}(o,\tau,\mathbf{P}_f)=\{(s_i,\theta_i)\}_{i=1}^{M},
\end{equation}
where $s_i\in[0,1]$ and $\theta_i$ denote the standing affordance score and base yaw at $p_i$. As shown in Fig.~\ref{fig:method}(a), the Q-Former~\cite{NEURIPS2023_9a6a435e} extracts instruction-conditioned visual queries from image features, while PointNet++~\cite{NIPS2017_d8bf84be} encodes global scene and floor point clouds into corresponding features. These three feature streams are fused in stages for point-wise prediction.

The terminal standing is $\hat{a}=(x_{i^{*}},y_{i^{*}},\theta_{i^{*}})\in SE(2)$, where $i^{*}=\arg\max_{i\in\mathcal{V}}s_i$ and $\mathcal{V}$ indexes the observed valid floor points.

Querying a vision-language model (VLM) offline via visual question answering (VQA) yields responses that are projected onto the observed floor to form initial affordance targets $y^{(0)}(p_i)$. Orientation labels are generated by projecting the target-plane normal onto the ground plane. These targets encode task-relevant standing preferences without explicitly evaluating downstream arm motion.

\subsection{Manipulation-Feasibility-Guided Standing Refinement}
\label{sec:feasibility_validation_method}
A standing pose for manipulation should be evaluated by the motion it enables after navigation, not only by where it is located in the observed scene.
StandReady therefore uses Manipulation Feasibility Validation during training to refine standing affordance supervision toward candidates that better support the complete reference manipulation motion.

\paragraph{Manipulation Feasibility Validation.}
The validator converts reusable offline manipulation assets into a standing-level reward. We use the set of successful trajectories collected from training scenes; for a training instance, $\xi$ denotes the task-matched reference trajectory used by the validator,
\begin{equation}
    \xi=\{T_{s,e}^{t}\}_{t=1}^{T},
\end{equation}
where $T_{s,e}^{t}$ denotes the end-effector pose at waypoint $t$ in a common scene frame. We also precompute robot-centric reachability and dexterity workspaces from the robot model, while the current RGB-D observation provides local geometry for base-footprint compatibility.

We evaluate the manipulation-motion conditions at all waypoints of the reference trajectory.
This provides waypoint-aggregated trajectory feasibility: the validator evaluates the complete reference motion at discrete waypoints, but does not claim continuous-time dynamic feasibility beyond the implemented checks.
Specifically, waypoint-wise IK yields arm configurations $q_a^t$ for reachable waypoints.
For each reachable configuration, we compute the local end-effector manipulability $D(q_a^t)$ from the translational Jacobian~\cite{yoshikawa1985manipulability} and the singularity-related conditioning $\kappa(q_a^t)$ from the full geometric Jacobian~\cite{togai1986application}.
The two terms are retained because manipulability measures local translational motion capacity, whereas conditioning penalizes near-singular configurations.

We aggregate reachability, manipulability, and singularity-related conditioning
over the reference trajectory into a normalized motion penalty
$C_{\mathrm{motion}}(a\mid\xi)$, where lower values indicate more favorable
manipulation-motion conditions. 
The base-footprint penalty $C_{\mathrm{base}}(a\mid o)$ is computed from
observation-derived local geometry and measures collision or compatibility cost
of the mobile base. 
The feasibility reward is then defined as
\begin{equation}
 S_{\mathrm{fea}}(a)
 =
 1
 -
 \lambda_m C_{\mathrm{motion}}(a\mid\xi)
 -
 \lambda_b C_{\mathrm{base}}(a\mid o),
\label{eq:fea_reward}
\end{equation}
where $\lambda_m$ and $\lambda_b$ balance manipulation-motion feasibility and
base-footprint compatibility.
This reward serves as a practical training-time surrogate for downstream
manipulation, rather than an unbiased estimate of policy success, and
only aims to construct refined affordance supervision.

\paragraph{Standing Refinement with Feasibility Reward.}
At refinement round $k$, the current predictor, parameterized by $\phi_k$, produces point-wise standing affordances and base orientations over the observed floor region.
We sample $N$ valid candidate standings from high-affordance regions, subject to floor-validity checks, $\mathcal{C}_{\phi_k}(o,\tau)=\{a_i\}_{i=1}^{N},$
where each candidate combines a sampled floor location with the orientation predicted by the current model. The feasibility validator evaluates these candidates with $S_{\mathrm{fea}}$, and the most feasible candidate is selected as
\begin{equation}
    \tilde{a}_k
    =
    \arg\max_{a\in\mathcal{C}_{\phi_k}(o,\tau)}
    S_{\mathrm{fea}}(a).
\end{equation}

Writing $\tilde p_k$ for the floor location of $\tilde a_k$, the refined target is constructed by increasing the affordance response around that location while retaining the Stage I prior:
\begin{equation}
 y^{(k+1)}(p)=(1-\alpha)y^{(0)}(p)+\alpha S_{\mathrm{fea}}(\tilde a_k)G_{\sigma}(p-\tilde p_k),
\end{equation}
where $\alpha$ and $\sigma$ are the target-mixture coefficient and spatial bandwidth of Gaussian kernel $G$, respectively. The orientation target at the selected location remains the generated orientation label. The predictor is fine-tuned on the updated targets. Because candidates are induced by the current predictor, both the candidate set and refined supervision evolve across refinement rounds, while the offline manipulation assets remain fixed.

% After the final round, only the standing affordance predictor is retained for single-forward deployment; reference trajectories, precomputed workspaces, and the feasibility validator are used only during training to construct refined supervision.

% In the preamble: \usepackage{graphicx,booktabs}
% Place standing_score_success_cropped.pdf next to the main .tex file,
% or add its directory to \graphicspath.
% In the preamble: \usepackage{graphicx,booktabs}
% Place standing_score_success_cropped.pdf next to the main .tex file,
% or add its directory to \graphicspath.

\section{Experiments}

\subsection{Overview}
\textbf{Simulation Setup.}
We conduct simulation experiments in RoboCasa365~\cite{robocasa365} across three robotic arms: Franka Emika Panda, Kinova3, and UR5e, and further evaluate cross-simulator generalization on pick-and-place tasks in ManiSkill3~\cite{taomaniskill3} using the Panda arm.
All arms use an omnidirectional mobile base and the same Panda gripper.
VLA policies $\pi_{0.5}$~\cite{pi05} and XR-1~\cite{team2026xiaomi} predict Cartesian end-effector actions for inverse-kinematics execution.
During downstream policy execution, the mobile base remains fixed at the predicted standing pose.
The VLA policies are trained jointly on the fixed-base RoboCasa human300 Panda demonstrations combined with successful task rollouts collected across all three arms.
Our evaluation comprises two complementary phases: a diagnostic study conducted strictly in RoboCasa training scenes (where human demonstration episodes exist to supply reference manipulation trajectories) across 15 tasks in 5 kitchen scenes (67 valid task--layout pairs) with the Panda arm and $\pi_{0.5}$ policy within 500 steps, followed by comprehensive cross-task and cross-embodiment benchmarking in test scenes across 25 tasks (15 seen and 10 novel unseen across up to 5 layouts) in RoboCasa365 alongside 6 unseen tasks in ManiSkill3 under a 1,500-step horizon.
All standing-selection methods share identical downstream policy weights, initial scene configurations, and execution horizons within each phase.
An episode is counted as successful only when the robot terminates at a standing pose from which the downstream policy completes the instructed manipulation task within the step horizon.

\textbf{Implementation Details.}
StandReady is trained in two stages. 
For Stage I, we collect 100K egocentric RGB-D observations from 2,000 RoboCasa scenes and query Qwen3.5-397B~\cite{qwen3.5} with VQA-style prompts to annotate task-relevant standing regions.
The VQA responses are projected onto the observed floor point cloud to generate standing affordance supervision. 
Orientation labels are generated geometrically from the target-plane normal projected onto the ground plane. 
For Stage II, candidate standings are evaluated by the manipulation feasibility reward in Eq.~(\ref{eq:fea_reward}); we set $\lambda_m=2.0$ and $\lambda_b=1.0$ for all tasks, chosen empirically from preliminary trials and kept fixed. 
For Manipulation Feasibility Validation, we collect reference manipulation trajectories across the 15 training tasks from 50 RoboCasa training scenes (one trajectory per scene) and precompute the robot-centric reachability and dexterity workspaces once.
At test time, the feasibility validator is removed, and StandReady selects the terminal standing pose with a single forward prediction.

\textbf{Baselines.}
We compare StandReady with five representative baselines covering complementary routes to terminal standing selection. 
\textbf{Mobi-$\pi$}~\cite{yang2025mobi} is a policy-aware standing-search method that reconstructs the test scene with 3D Gaussian Splatting and searches for a base pose compatible with the downstream manipulation policy. 
\textbf{N2M}~\cite{ChaiN2MICML} learns policy-preferred manipulation base poses from successful policy rollouts and predicts their distribution from ego-centric RGB point clouds.
\textbf{LeLaN}~\cite{pmlr-v270-hirose25b} is a language-conditioned last-meter approaching method that predicts base actions from egocentric observations and instructions. 
\textbf{NavAff}~\cite{MoMaKitchen} predicts floor-level manipulation affordances from egocentric observations and point-cloud features, making it the closest direct affordance-prediction baseline to StandReady.
\textbf{GPT-6.1 Sol}~\cite{openai2026gpt61sol} predicts a task-conditioned standing location zero-shot by selecting a floor pixel from a single RGB image and a language instruction.

\subsection{Feasibility Score Validation and Diagnostic Comparison}
\label{sec:feasibility_validation}

\begin{table}[t]
  \centering
  \begin{minipage}[t]{0.52\linewidth}
    \vspace{0pt}
    \centering
    \setlength{\abovecaptionskip}{3pt}
    \setlength{\belowcaptionskip}{0pt}
    \includegraphics[width=0.93\linewidth]{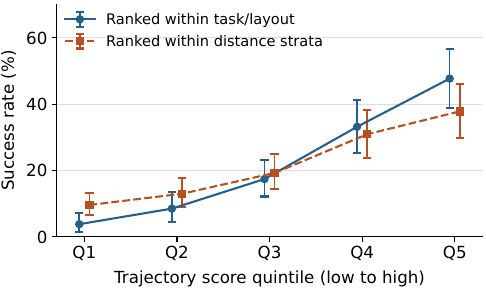}\par
    \makeatletter
    \def\@captype{figure}
    \makeatother
    \caption{Validation of the trajectory feasibility score.
Success rates across five score quintiles (\textbf{Q1}--\textbf{Q5}, partitioning candidate poses into five equal-sized bins from lowest to highest $S_{\mathrm{fea}}$) for 27,635 rollouts from 67 valid task--layout pairs across 15 tasks and 5 layouts in RoboCasa training scenes. Both curves include only poses with a base-to-target distance of at most $1.05$\,m. Error bars show $95\%$ cluster bootstrap confidence intervals from 10,000 resamples.}
    \label{fig:standing-score-success}
  \end{minipage}\hfill
  \begin{minipage}[t]{0.46\linewidth}
    \vspace{0pt}
    \setlength{\abovecaptionskip}{0pt}
    \setlength{\belowcaptionskip}{3pt}
    \caption{Diagnostic evaluation of feasibility criteria and bounds.
 Evaluation across 67 valid task--layout pairs in RoboCasa training scenes with Panda and $\pi_{0.5}$.
      Top block filters candidate rollouts in a $2.0\times1.0\,\mathrm{m}$ window by reachability at initial contact or full motion.
      Bottom block evaluates explicit placements (10 trials per pair): Semantic geometry fuses 10 views; Demonstration base pose uses the human training origin; and Feasibility validator maximizes $S_{\mathrm{fea}}$ within $0.5\,\mathrm{m}$ of that origin.}
    \label{tab:standing-score-success}

    \footnotesize
    \renewcommand{\arraystretch}{1.05}
    \setlength{\tabcolsep}{0pt}
    \centering
    \begin{tabular}{@{}l@{\hspace{3pt}}r@{\hspace{3pt}}r@{}}
      \toprule
      Base placement condition & Success/total & SR (\%) \\
      \midrule
      Random ($2.0\times1.0\,\mathrm{m}$) & 8,826/33,500 & 26.35 \\
      \quad + Initial-contact IK & 8,627/19,965 & 43.21 \\
      \quad + Full-trajectory IK & 7,605/14,847 & 51.22 \\
      \midrule
      Semantic geometry (10-view) & 364/670 & 54.33 \\
      Demonstration base pose & 426/670 & 63.58 \\
      Feasibility validator (Ours) & 427/670 & \textbf{63.73} \\
      \bottomrule
    \end{tabular}
  \end{minipage}
\end{table}

To evaluate whether Manipulation Feasibility Validation (Section~\ref{sec:feasibility_validation_method}) reliably reflects downstream manipulation conditions, we first examine the empirical correlation between its feasibility reward $S_{\mathrm{fea}}$ (Eq.~\ref{eq:fea_reward}) and task success. 
Across 67 task--layout pairs, candidate standing poses are sampled within a predefined region, scored via $S_{\mathrm{fea}}$, and evaluated by executing the downstream policy. 
When candidate poses within each task--layout pair are ranked by $S_{\mathrm{fea}}$ and partitioned into five equal-sized quintiles from lowest to highest, denoted as \textbf{Q1} through \textbf{Q5}, task success increases monotonically with $S_{\mathrm{fea}}$, as shown by the solid curve in Fig.~\ref{fig:standing-score-success}. 
Crucially, this upward trend persists when ranking poses within $0.10$\,m base-to-target distance bands, as indicated by the dashed curve, confirming that $S_{\mathrm{fea}}$ captures genuine kinematic and geometric feasibility rather than merely serving as a proxy for target proximity.

To isolate how different kinematic and geometric criteria affect downstream execution, Table~\ref{tab:standing-score-success} compares candidate filtering strategies and explicit placement baselines. In the top block, kinematic filtering substantially improves over random placement, which yields only 26.35\% success. Furthermore, extending reachability checks from initial contact alone to the full reference trajectory increases the success rate from 43.21\% to 51.22\%, representing an improvement of 8.01 percentage points and confirming that single-waypoint reachability is insufficient. In the bottom block, maximizing $S_{\mathrm{fea}}$ within $0.5$\,m of the demonstration origin achieves 63.73\% success, outperforming 10-view semantic geometry at 54.33\% by 9.40 percentage points and closely matching the policy's in-distribution demonstration pose at 63.58\%. This parity confirms that $S_{\mathrm{fea}}$ reliably captures execution-favorable standing conditions for supervising Stage~II refinement.

\subsection{Main Results}

\begin{table}[t]
  \centering
  \begingroup

  \definecolor{bestbg}{HTML}{F6B8BB}
  \definecolor{nearbg}{HTML}{FADBB8}
  \definecolor{closebg}{HTML}{FFF1BD}
  \definecolor{baselinebg}{HTML}{EEEEEE}

  \caption{Manipulation success across tasks and robot embodiments. Superscripts give the difference from the VLA baseline in percentage points (pp), and subscripts give successful/planned episodes.
Among standing methods, \colorbox{bestbg}{\textbf{Best}} marks the highest rate, with \colorbox{nearbg}{$0<\delta\leq5$} and \colorbox{closebg}{$5<\delta\leq10$} denoting pp gaps $\delta$ to the best rate.
Gray marks the VLA reference (evaluated with base positions perturbed within 10\,cm of demonstration origins to gauge task difficulty).
Mobi-$\pi$ is evaluated on seen tasks because its search objective relies on a reference manipulation-viewpoint image, which is outside the language-conditioned zero-shot protocol of the unseen tasks.}
  \label{tab:cross-task-embodiment-success}

  \scriptsize
  \setlength{\tabcolsep}{1.2pt}
  \renewcommand{\arraystretch}{1.02}

  \newcommand{\SRscript}[1]{\text{\fontsize{4}{4.5}\selectfont #1}}
  \newcommand{\SRentry}[3]{%
    \ensuremath{\text{#1\%}^{\SRscript{#2\,pp}}_{\SRscript{(#3)}}}}
  \newcommand{\SRbest}[3]{%
    \cellcolor{bestbg}\SRentry{\textbf{#1}}{#2}{#3}}
  \newcommand{\SRnear}[3]{\cellcolor{nearbg}\SRentry{#1}{#2}{#3}}
  \newcommand{\SRclose}[3]{\cellcolor{closebg}\SRentry{#1}{#2}{#3}}
  \newcommand{\SRbase}[2]{%
    \ensuremath{\text{\textbf{#1\%}}_{\SRscript{(#2)}}}}
  \newcommand{\SRmissing}{\textemdash}

  \newsavebox{\SRRoboCasaBox}
  \begin{lrbox}{\SRRoboCasaBox}
  \begin{tabular}{@{}l*{8}{c}@{}}
    \toprule
    & \multicolumn{2}{c}{Panda}
    & \multicolumn{2}{c}{Kinova3}
    & \multicolumn{2}{c}{UR5e}
    & \multicolumn{2}{c}{Overall} \\
    \cmidrule(lr){2-3}\cmidrule(lr){4-5}
    \cmidrule(lr){6-7}\cmidrule(lr){8-9}
    Method & Pi0.5 & XR-1 & Pi0.5 & XR-1 & Pi0.5 & XR-1 & Pi0.5 & XR-1 \\
    \midrule

    \multicolumn{9}{@{}l}{\textbf{RoboCasa365}\quad\textit{Seen tasks (15)}} \\
    \addlinespace[1.5pt]

    LeLaN
      & \SRentry{6.90}{-47.46}{49/710} & \SRentry{6.90}{-56.06}{49/710}
      & \SRentry{2.96}{-24.65}{21/710} & \SRentry{3.24}{-38.59}{23/710}
      & \SRentry{3.10}{-26.34}{22/710} & \SRentry{3.52}{-26.62}{25/710}
      & \SRentry{4.32}{-32.82}{92/2130} & \SRentry{4.55}{-40.42}{97/2130} \\

    NavAff
      & \SRentry{14.23}{-40.14}{101/710} & \SRentry{10.70}{-52.25}{76/710}
      & \SRentry{9.15}{-18.45}{65/710} & \SRentry{8.17}{-33.66}{58/710}
      & \SRentry{9.72}{-19.72}{69/710} & \SRentry{7.18}{-22.96}{51/710}
      & \SRentry{11.03}{-26.10}{235/2130} & \SRentry{8.69}{-36.29}{185/2130} \\

    GPT-6.1 Sol
      & \SRentry{26.48}{-27.89}{188/710} & \SRentry{24.79}{-38.17}{176/710}
      & \SRentry{18.87}{-8.73}{134/710} & \SRentry{20.70}{-21.13}{147/710}
      & \SRnear{20.70}{-8.73}{147/710} & \SRnear{21.27}{-8.87}{151/710}
      & \SRentry{22.02}{-15.12}{469/2130} & \SRentry{22.25}{-22.72}{474/2130} \\

    MobiPi
      & \SRclose{34.51}{-19.86}{245/710} & \SRclose{34.79}{-28.17}{247/710}
      & \SRclose{31.13}{+3.52}{221/710} & \SRclose{29.72}{-12.11}{211/710}
      & \SRclose{15.92}{-13.52}{113/710} & \SRclose{16.90}{-13.24}{120/710}
      & \SRclose{27.18}{-9.95}{579/2130} & \SRclose{27.14}{-17.84}{578/2130} \\

    N2M
      & \SRclose{37.32}{-17.04}{265/710} & \SRnear{39.58}{-23.38}{281/710}
      & \SRentry{25.07}{-2.54}{178/710} & \SRclose{27.75}{-14.08}{197/710}
      & \SRbest{23.24}{-6.20}{165/710} & \SRbest{22.96}{-7.18}{163/710}
      & \SRclose{28.54}{-8.59}{608/2130} & \SRnear{30.09}{-14.88}{641/2130} \\

    \textbf{StandReady}
      & \SRbest{44.08}{-10.28}{313/710} & \SRbest{43.66}{-19.30}{310/710}
      & \SRbest{36.90}{+9.30}{262/710} & \SRbest{34.79}{-7.04}{247/710}
      & \SRnear{21.13}{-8.31}{150/710} & \SRnear{18.87}{-11.27}{134/710}
      & \SRbest{34.04}{-3.10}{725/2130} & \SRbest{32.44}{-12.54}{691/2130} \\

    \addlinespace[2pt]
    \rowcolor{baselinebg}
    \textbf{VLA baseline}
      & \SRbase{54.37}{386/710} & \SRbase{62.96}{447/710}
      & \SRbase{27.61}{196/710} & \SRbase{41.83}{297/710}
      & \SRbase{29.44}{209/710} & \SRbase{30.14}{214/710}
      & \SRbase{37.14}{791/2130} & \SRbase{44.98}{958/2130} \\

    \addlinespace[1.5pt]
    \midrule
    \multicolumn{9}{@{}l}{\textbf{RoboCasa365}\quad\textit{Unseen tasks (10)}} \\
    \addlinespace[1.5pt]

    LeLaN
      & \SRentry{14.04}{-51.70}{66/470} & \SRentry{17.66}{-54.47}{83/470}
      & \SRentry{6.17}{-31.70}{29/470} & \SRentry{11.06}{-35.74}{52/470}
      & \SRentry{7.02}{-27.87}{33/470} & \SRentry{4.26}{-24.47}{20/470}
      & \SRentry{9.08}{-37.09}{128/1410} & \SRentry{10.99}{-38.23}{155/1410} \\

    NavAff
      & \SRentry{16.60}{-49.15}{78/470} & \SRentry{16.81}{-55.32}{79/470}
      & \SRentry{10.00}{-27.87}{47/470} & \SRentry{12.13}{-34.68}{57/470}
      & \SRentry{8.94}{-25.96}{42/470} & \SRentry{8.30}{-20.43}{39/470}
      & \SRentry{11.84}{-34.33}{167/1410} & \SRentry{12.41}{-36.81}{175/1410} \\

    GPT-6.1 Sol
      & \SRentry{29.36}{-36.38}{138/470} & \SRentry{24.89}{-47.23}{117/470}
      & \SRentry{18.30}{-19.57}{86/470} & \SRentry{18.51}{-28.30}{87/470}
      & \SRentry{16.81}{-18.09}{79/470} & \SRentry{13.19}{-15.53}{62/470}
      & \SRentry{21.49}{-24.68}{303/1410} & \SRentry{18.87}{-30.35}{266/1410} \\

    % MobiPi
    %   & \SRmissing & \SRmissing & \SRmissing & \SRmissing
    %   & \SRmissing & \SRmissing & \SRmissing & \SRmissing \\

    N2M
      & \SRentry{40.21}{-25.53}{189/470} & \SRentry{41.91}{-30.21}{197/470}
      & \SRentry{24.89}{-12.98}{117/470} & \SRentry{31.28}{-15.53}{147/470}
      & \SRclose{23.83}{-11.06}{112/470} & \SRentry{16.38}{-12.34}{77/470}
      & \SRentry{29.65}{-16.52}{418/1410} & \SRentry{29.86}{-19.36}{421/1410} \\

    \textbf{StandReady}
      & \SRbest{50.85}{-14.89}{239/470} & \SRbest{56.38}{-15.74}{265/470}
      & \SRbest{44.04}{+6.17}{207/470} & \SRbest{44.47}{-2.34}{209/470}
      & \SRbest{30.43}{-4.47}{143/470} & \SRbest{26.60}{-2.13}{125/470}
      & \SRbest{41.77}{-4.40}{589/1410} & \SRbest{42.48}{-6.74}{599/1410} \\

    \addlinespace[2pt]
    \rowcolor{baselinebg}
    \textbf{VLA baseline}
      & \SRbase{65.74}{309/470} & \SRbase{72.13}{339/470}
      & \SRbase{37.87}{178/470} & \SRbase{46.81}{220/470}
      & \SRbase{34.89}{164/470} & \SRbase{28.72}{135/470}
      & \SRbase{46.17}{651/1410} & \SRbase{49.22}{694/1410} \\
    \bottomrule
  \end{tabular}
  \end{lrbox}
  \resizebox{\linewidth}{!}{\usebox{\SRRoboCasaBox}}%

  \par\smallskip

  \begin{tabularx}{\linewidth}{@{}l*{6}{>{\centering\arraybackslash}X}@{}}

  \multicolumn{7}{@{}l}{
    \textbf{ManiSkill3}
    \quad \textit{Unseen tasks (6)}
    \quad \textit{Panda}
  } \\
      
    \addlinespace[3pt]
    & LeLaN & NavAff & \shortstack{GPT-6.1 Sol} & N2M
    & \textbf{StandReady}
    & \cellcolor{baselinebg}\shortstack{\textbf{VLA} \textbf{baseline}} \\
    \midrule

    Pi0.5
      & \SRentry{19.17}{-28.33}{23/120} & \SRentry{40.83}{-6.67}{49/120}
      & \SRentry{42.50}{-5.00}{51/120} & \SRentry{50.83}{+3.33}{61/120}
      & \SRbest{63.33}{+15.83}{76/120} & \cellcolor{baselinebg}\SRbase{47.50}{57/120} \\

    XR-1
      & \SRentry{15.00}{-57.50}{18/120} & \SRclose{70.00}{-2.50}{84/120}
      & \SRentry{60.83}{-11.67}{73/120} & \SRnear{77.50}{+5.00}{93/120}
      & \SRbest{80.00}{+7.50}{96/120} & \cellcolor{baselinebg}\SRbase{72.50}{87/120} \\
    \bottomrule
  \end{tabularx}

  \endgroup
\end{table}

\begin{figure}[t]
    \centering
    \includegraphics[width=1.0\linewidth]{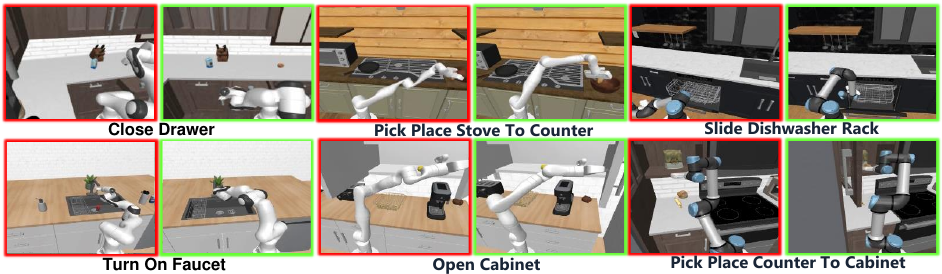}
    \caption{Qualitative analysis of how terminal standing poses affect downstream execution.
    Six representative manipulation tasks are evaluated across three robot embodiments: Panda (left), Kinova Gen3 (center), and UR5e (right).
    For each task, paired snapshots contrast an unfavorable terminal standing pose (red borders, leading to reachability limits, arm collisions, or awkward joint configurations) with a favorable standing pose (green borders, providing adequate reach and well-conditioned arm postures).
    This highlights that initial base placement directly dictates the visual and kinematic conditions under which the downstream manipulation policy executes.
    }
    \label{fig:qualitative}
\end{figure}

To assess whether trajectory-feasibility-guided standing prediction generalizes reliably under diverse physical and visual conditions, we benchmark StandReady across seen and novel unseen manipulation tasks, diverse kitchen layouts, and three robot embodiments in RoboCasa365 and ManiSkill3.
As summarized in Table~\ref{tab:cross-task-embodiment-success}, StandReady achieves the highest or near-highest success rate across the vast majority of evaluated settings under both $\pi_{0.5}$ and XR-1 downstream policies, outperforming the strongest learned baseline, N2M, by 5.50 and 12.12 percentage points overall on seen and unseen tasks under $\pi_{0.5}$.
The higher absolute success rates observed on the 10 novel unseen tasks simply reflect that these tasks are inherently less challenging for the policy, as evidenced by the higher VLA baseline of 46.17\% on unseen tasks compared with 37.14\% on seen tasks under $\pi_{0.5}$.
When measuring the performance gap relative to this baseline, StandReady consistently maintains the narrowest margin across both splits, trailing the baseline by only 3.10 percentage points on seen tasks and 4.40 percentage points on unseen tasks under $\pi_{0.5}$.
Across robot embodiments, StandReady discovers poses tailored to Kinova3's distinct geometry, improving task success from 27.61\% to 36.90\% on seen tasks and from 37.87\% to 44.04\% on unseen tasks under $\pi_{0.5}$, thereby surpassing the Panda-calibrated demonstration baseline by 9.29 and 6.17 percentage points, respectively.
On the bulkier UR5e arm, it remains highly competitive, achieving strong unseen task gains while slightly trailing N2M on seen tasks.
Similarly, in ManiSkill3, while fixed demonstration-derived offsets degrade under cross-simulator transfer, StandReady dynamically optimizes standing placement for the novel layout, outperforming all comparative baselines and improving success over the unadapted VLA reference from 47.50\% to 63.33\% under $\pi_{0.5}$ and from 72.50\% to 80.00\% under XR-1, representing gains of 15.83 and 7.50 percentage points, respectively.

Analyzing comparative methods highlights clear architectural trade-offs across standing-selection paradigms.
Given only a single egocentric observation, frontier foundation models like GPT-6.1 Sol provide reasonable semantic grounding, achieving an overall success rate of 22.02\% on seen tasks and 21.49\% on unseen tasks under $\pi_{0.5}$, but lack the 3D kinematic awareness necessary to reason about joint limits, arm reachability, or base collisions.
Meanwhile, although N2M benefits from dedicated per-task training on seen tasks, its lack of instruction conditioning necessitates borrowing proxy weights on novel unseen tasks, leading to policy-pose misalignment.
Conversely, search-based methods face both representational and computational bottlenecks: Mobi-$\pi$ relies on global DINO visual similarity, where small interactive objects are easily diluted by background clutter, while its online 3D Gaussian Splatting search incurs an average latency of 452.2\,s per episode.
In contrast, feedforward prediction models like StandReady and N2M eliminate test-time optimization entirely, requiring an average execution time of only 0.40\,s and 0.52\,s per episode, respectively.
This represents a speedup of roughly three orders of magnitude over online search, demonstrating the practical necessity of offline-supervised standing prediction for real-time mobile deployment.

Fig.~\ref{fig:qualitative} illustrates how terminal standing placement directly governs downstream execution conditions across robot embodiments.
First, trajectory-level evaluation ensures the base balances both initial interaction and terminal placement in multi-waypoint tasks, such as \textit{Pick Place Stove To Counter}, \textit{Open Cabinet}, and \textit{Pick Place Counter To Cabinet}, preventing the arm from running out of reach midway through manipulation.
Second, by explicitly penalizing the trajectory motion cost $C_{\mathrm{motion}}$ in Eq.~(\ref{eq:fea_reward}), feasibility scoring discourages near-singular configurations that exhaust arm redundancy and reduce manipulability.
In deep fixtures such as \textit{Turn On Faucet}, suboptimal placement leaves the arm overstretched and poorly conditioned, which is a common failure mode across baselines, whereas favorable standing preserves well-conditioned arm dexterity.
Finally, favorable standings preserve an unobstructed line of sight to interactive surfaces, avoiding initial visual blind spots that derail policy execution in tasks such as \textit{Close Drawer} and \textit{Slide Dishwasher Rack}.

\begin{table}[!t]
  \centering
  \begin{minipage}[t]{0.55\linewidth}
    \vspace{0pt}
    \setlength{\abovecaptionskip}{0pt}
    \setlength{\belowcaptionskip}{3pt}
    \caption{Ablation of Stage II reward components and refinement progression.
      Evaluation across 15 RoboCasa365 tasks (9 articulated interaction and 6 pick-to-place tasks) with Panda and $\pi_{0.5}$.
      S1 denotes Stage I VQA supervision, and S2 denotes manipulation-feasibility-guided refinement.
      $R$, $C_b$ ($C_{\mathrm{base}}$), and $C_m$ ($C_{\mathrm{motion}}$) denote reachability, base-footprint cost, and trajectory-level motion cost, respectively.
      The early and final rows report checkpoints from S2 refinement combining $C_b$ and $C_m$.
      Superscripts show the change from S1 in percentage points (pp), and subscripts report successful/planned episodes.}
    \label{tab:reward_ablation}
    \centering
    \scriptsize
    \setlength{\tabcolsep}{1.8pt}
    \renewcommand{\arraystretch}{1.15}
    \newcommand{\RAscript}[1]{\text{\fontsize{4}{4.5}\selectfont #1}}
    \newcommand{\RAentry}[3]{%
      \ensuremath{\text{#1\%}^{\RAscript{#2\,pp}}_{\RAscript{(#3)}}}}
    \newcommand{\RAbase}[2]{%
      \ensuremath{\text{#1\%}_{\RAscript{(#2)}}}}
    \begin{tabular*}{\linewidth}{@{}l@{\extracolsep{\fill}}ccc@{}}
      \toprule
      & \multicolumn{3}{c}{Success Rate (\%) $\uparrow$} \\
      \cmidrule(lr){2-4}
      Training setup
        & \shortstack{Open, Close,\\Slide \& Turn (9)}
        & \shortstack{Pick to\\Place (6)}
        & \shortstack{Overall\\(15)} \\
      \midrule
      S1: VQA
        & \RAbase{22.14}{93/420} & \RAbase{14.14}{41/290} & \RAbase{18.87}{134/710} \\
      S2: $R$
        & \RAentry{29.29}{+7.14}{123/420} & \RAentry{31.03}{+16.89}{90/290}
        & \RAentry{30.00}{+11.13}{213/710} \\
      S2: $R+C_b$
        & \RAentry{32.14}{+10.00}{135/420} & \RAentry{30.00}{+15.86}{87/290}
        & \RAentry{31.27}{+12.39}{222/710} \\
      \shortstack[l]{S2: $C_b+C_m$(early)}
        & \RAentry{26.19}{+4.05}{110/420} & \RAentry{32.41}{+18.28}{94/290}
        & \RAentry{28.73}{+9.86}{204/710} \\
      \shortstack[l]{S2: $C_b+C_m$(final)}
        & \RAentry{44.29}{+22.14}{186/420} & \RAentry{43.79}{+29.66}{127/290}
        & \RAentry{44.08}{+25.21}{313/710} \\
      \bottomrule
    \end{tabular*}
  \end{minipage}\hfill
  \begin{minipage}[t]{0.43\linewidth}
    \vspace{0pt}
    \centering
    \setlength{\abovecaptionskip}{3pt}
    \setlength{\belowcaptionskip}{0pt}
    \includegraphics[width=\linewidth]{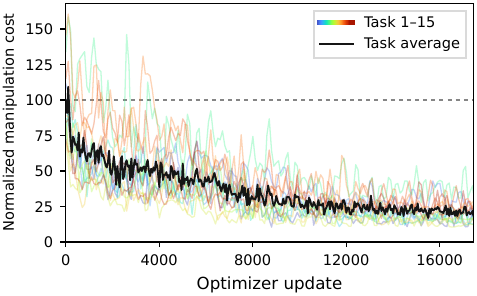}\par
    \makeatletter
    \def\@captype{figure}
    \makeatother
    \caption{Progression of trajectory motion penalty during refinement.
      Normalized trajectory-level motion penalty $C_{\mathrm{motion}}$ over optimizer updates across all 15 tasks (colored curves) and their average (dark curve).
      Values are normalized relative to the Stage~I baseline ($100$, dashed line).
      Lower $C_{\mathrm{motion}}$ indicates more favorable kinematic manipulability along reference end-effector trajectories.}
    \label{fig:refinement_ablation}
  \end{minipage}
\end{table}

\subsection{Ablation Study}

This ablation study examines how individual feasibility reward components in Stage~II transform the initial VQA standing prior into manipulation-ready supervision.
As shown in Table~\ref{tab:reward_ablation}, the Stage~I VQA baseline achieves an overall success rate of only 18.87\%, performing particularly poorly on multi-stage \textit{Pick to Place} tasks with only 14.14\% success, where static semantic priors fail to account for multi-waypoint arm execution.
Incorporating basic robot-centric reachability $R$ increases overall success from 18.87\% to 30.00\%, representing an improvement of 11.13 percentage points, and more than doubles pick-to-place success from 14.14\% to 31.03\%, yielding a gain of 16.89 percentage points. This confirms that kinematic filtering effectively eliminates visually plausible yet physically unreachable standings.
Adding base-footprint clearance $R+C_b$ further benefits articulated tasks, raising the success rate from 29.29\% to 32.14\%, an increase of 2.85 percentage points, where base placement must accommodate local counter and cabinet geometry.
Crucially, the final refinement combining base and motion costs, $C_b+C_m$, achieves the highest performance across both articulated interactions at 44.29\% and pick-to-place tasks at 43.79\%.
This configuration attains an overall success rate of 44.08\%, delivering an improvement of 25.21 percentage points over the 18.87\% achieved in Stage~I, and confirms that jointly optimizing manipulability, conditioning, and base clearance is essential.

Comparing the early and final checkpoints in Table~\ref{tab:reward_ablation} highlights that refinement operates as a progressive supervision-updating process rather than a static relabeling step.
While the early checkpoint initiates affordance shifts toward feasible regions with an overall success rate of 28.73\%, representing an improvement of 9.86 percentage points over Stage~I, optimal performance requires iterative co-evolution of candidate proposals and refined supervision targets across rounds.
Figure~\ref{fig:refinement_ablation} provides a direct diagnostic view of this optimization dynamic: across all 15 individual tasks, the normalized trajectory-level motion penalty $C_{\mathrm{motion}}$ steadily decreases over 16,300 optimizer updates, converging to approximately 20\% of its initial Stage~I value.
Together, Table~\ref{tab:reward_ablation} and Figure~\ref{fig:refinement_ablation} demonstrate that Stage~II refinement systematically reshapes standing affordances toward poses that provide well-conditioned initial execution states for downstream manipulation.

\subsection{Real-World Experiments}

We evaluate real-world transfer on a four-wheel-steering mobile manipulator with a 6-DOF AgileX Piper arm, a wrist-mounted RealSense D435, two head-mounted Gemini 2XL RGB-D cameras, and a MID360 LiDAR used with FAST-LIO2~\cite{xu2022fast} for state estimation.
One head camera provides the egocentric RGB-D observation for standing-pose prediction, and the other provides visual input to the XR-1 VLA policy.
We evaluate three articulated-object tasks and three pick-and-place tasks.
For each task, each autonomous method predicts one terminal standing pose from a single observation at each of four or five initial approach locations.
Each selected pose is evaluated in two trials, in which the robot navigates to the pose and executes the manipulation with XR-1.

\begin{figure}[t]
    \centering
    \includegraphics[width=1.0\linewidth]{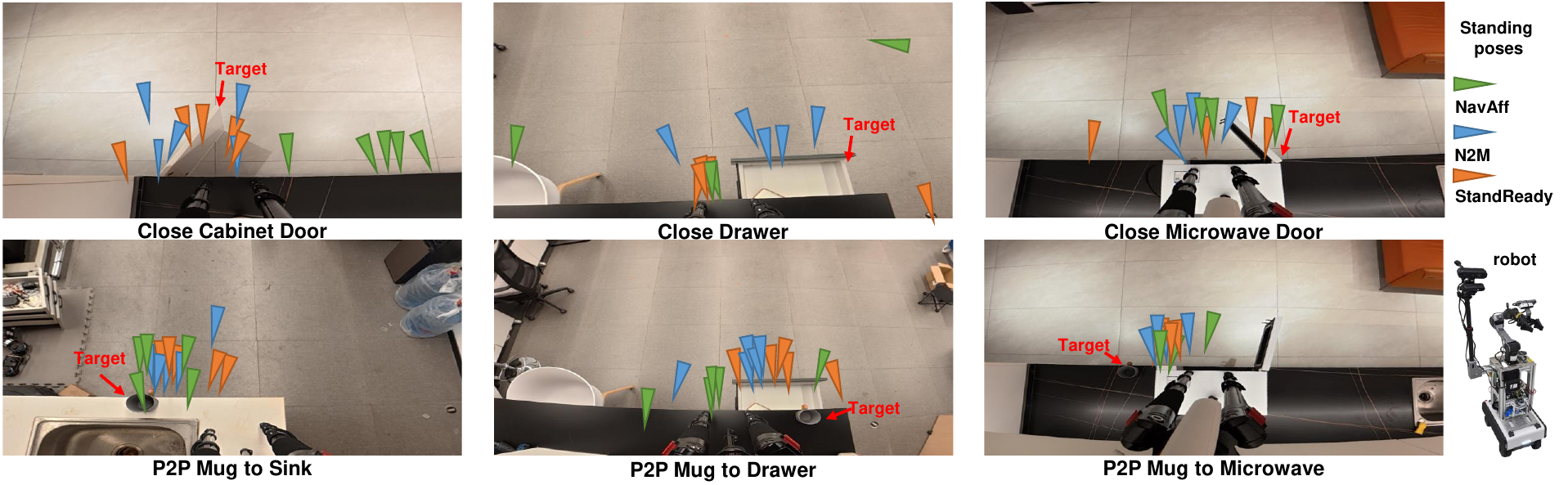}
    \caption{Predicted standing poses across six real-world tasks.
      Top-down views overlay terminal base poses predicted by NavAff (green),
      N2M (blue), and StandReady (orange). Directional wedges mark base positions
      and headings, and red arrows point to the target fixtures. The right inset
      shows the mobile manipulator used in the experiments.
    }
    \label{fig:realworld}
\end{figure}

As shown in Table~\ref{tab:realworld_success}, StandReady achieves the highest overall success rate among the autonomous methods at 59.3\% (32/54), followed by N2M at 53.7\% (29/54) and NavAff at 35.2\% (19/54).
StandReady records one additional success over N2M on each pick-and-place task, accounting for all three additional successes overall.
Human-selected poses yield 77.8\% (42/54).
Figure~\ref{fig:realworld} shows that StandReady's predicted poses generally cluster in front of the target fixtures.
N2M also produces clusters, while NavAff's poses are more dispersed.
These results suggest that trajectory-feasibility priors learned in simulation can support standing-pose selection for real-world VLA execution.

\begin{table}[t]
  \centering
  \caption{Real-world task-completion success rates under XR-1 policy execution. Parentheses report successful trials over total trials, and Overall pools trials across all six tasks. P2P denotes pick-and-place, and Micro. denotes microwave. Humans is the reference condition with human-selected standing poses.
  }
  \label{tab:realworld_success}
  \scriptsize
  \setlength{\tabcolsep}{1.8pt}
  \renewcommand{\arraystretch}{1.05}
  \begin{tabular*}{\linewidth}{@{}l@{\extracolsep{\fill}}cccccc|c@{}}
    \toprule
    Method 
      & \shortstack{Close Drawer} 
      & \shortstack{Close Micro.} 
      & \shortstack{Close Cabinet} 
      & \shortstack{P2P Sink} 
      & \shortstack{P2P Micro.} 
      & \shortstack{P2P Drawer} 
      & \textbf{Overall} \\
    \midrule
    NavAff 
      & 20.0\% \tiny{(2/10)} 
      & 50.0\% \tiny{(4/8)} 
      & 0.0\% \tiny{(0/8)} 
      & 60.0\% \tiny{(6/10)} 
      & 62.5\% \tiny{(5/8)} 
      & 20.0\% \tiny{(2/10)} 
      & 35.2\% \tiny{(19/54)} \\
    N2M 
      & 50.0\% \tiny{(5/10)} 
      & 62.5\% \tiny{(5/8)} 
      & 12.5\% \tiny{(1/8)} 
      & 80.0\% \tiny{(8/10)} 
      & 62.5\% \tiny{(5/8)} 
      & 50.0\% \tiny{(5/10)} 
      & 53.7\% \tiny{(29/54)} \\
    \textbf{StandReady} 
      & 50.0\% \tiny{(5/10)} 
      & 50.0\% \tiny{(4/8)} 
      & 25.0\% \tiny{(2/8)} 
      & 90.0\% \tiny{(9/10)} 
      & 75.0\% \tiny{(6/8)} 
      & 60.0\% \tiny{(6/10)} 
      & \textbf{59.3\%} \tiny{\textbf{(32/54)}} \\
    \midrule
    Humans
      & 80.0\% \tiny{(8/10)} 
      & 75.0\% \tiny{(6/8)} 
      & 37.5\% \tiny{(3/8)} 
      & 90.0\% \tiny{(9/10)} 
      & 75.0\% \tiny{(6/8)} 
      & 100.0\% \tiny{(10/10)} 
      & 77.8\% \tiny{(42/54)} \\
    \bottomrule
  \end{tabular*}
\end{table}

\section{Conclusion}
In this paper, we study where a mobile manipulator should stand before executing a downstream manipulation policy. 
We propose StandReady, a task-conditioned standing affordance predictor trained with manipulation-feasibility-guided standing refinement. 
By transferring manipulation-feasibility-guided candidate evaluation into training supervision, StandReady improves terminal standing selection in RoboCasa while retaining single-forward deployment.
Future work will explore stronger 3D scene representation backbones and combine trajectory-level feasibility with policy-aware visual compatibility, which may reduce cross-task interference during multi-task refinement and improve success on precision-sensitive manipulation tasks.

\subsection*{AI Use Statement}
In this work, generative AI tools were used for the following aspects:
\begin{itemize}[leftmargin=*,noitemsep,topsep=0pt]
    \item \textbf{Dataset Annotation:} We utilized Qwen3.5-397B to generate offline VQA-based standing targets for Stage-I supervision, as detailed in the main paper and Appendix~\ref{app:vqa_supervision}. All candidate annotations were geometrically grounded, filtered, and verified through our proposed pipeline.
    \item \textbf{Writing Assistance:} Large language models were employed solely for grammatical error checking and language refinement of the manuscript text.
\end{itemize}
The authors reviewed and verified all AI-assisted material and take full responsibility for the final content of this paper.

% ICLR 2027 requires an AI use statement before the references. Add the
% completed disclosure here after checking the conference's AI Policy for Authors.
% \subsection*{AI use statement}
% [Replace this comment with the required disclosure.]

\bibliography{aaai2027}

\begin{thebibliography}{41}
\providecommand{\natexlab}[1]{#1}
\providecommand{\url}[1]{\texttt{#1}}
\expandafter\ifx\csname urlstyle\endcsname\relax
  \providecommand{\doi}[1]{doi: #1}\else
  \providecommand{\doi}{doi: \begingroup \urlstyle{rm}\Url}\fi

\bibitem[Black et~al.(2025)Black, Brown, Driess, Esmail, Equi, Finn, Fusai, Groom, Hausman, Ichter, et~al.]{black2025pi0}
Kevin Black, Noah Brown, Danny Driess, Adnan Esmail, Michael~Robert Equi, Chelsea Finn, Niccolo Fusai, Lachy Groom, Karol Hausman, Brian Ichter, et~al.
\newblock $\pi_0$: A vision-language-action flow model for general robot control.
\newblock In \emph{Proceedings of Robotics: Science and Systems}, Los Angeles, CA, USA, June 2025.
\newblock \doi{10.15607/RSS.2025.XXI.010}.

\bibitem[Chai et~al.(2026)Chai, Lee, and Lim]{ChaiN2MICML}
Kaixin Chai, Hyunjun Lee, and Joseph~J Lim.
\newblock {N}2{M}: Bridging navigation and manipulation by learning pose preference from rollout.
\newblock In Tong Zhang, Miroslav Dudik, Martin Jaggi, Alekh Agarwal, Sharon Li, Dale Schuurmans, Jerry Zhu, Felix Berkenkamp, Hanze Dong, and Alberto Bietti (eds.), \emph{Proceedings of the 43rd International Conference on Machine Learning}, volume 306 of \emph{Proceedings of Machine Learning Research}, pp.\  12363--12382. PMLR, 06--11 Jul 2026.
\newblock URL \url{https://proceedings.mlr.press/v306/chai26a.html}.

\bibitem[Dai et~al.(2023)Dai, Li, LI, Tiong, Zhao, Wang, Li, Fung, and Hoi]{NEURIPS2023_9a6a435e}
Wenliang Dai, Junnan Li, DONGXU LI, Anthony Tiong, Junqi Zhao, Weisheng Wang, Boyang Li, Pascale~N Fung, and Steven Hoi.
\newblock Instructblip: Towards general-purpose vision-language models with instruction tuning.
\newblock In A.~Oh, T.~Naumann, A.~Globerson, K.~Saenko, M.~Hardt, and S.~Levine (eds.), \emph{Advances in Neural Information Processing Systems}, volume~36, pp.\  49250--49267. Curran Associates, Inc., 2023.
\newblock \doi{10.52202/075280-2142}.
\newblock URL \url{https://proceedings.neurips.cc/paper_files/paper/2023/file/9a6a435e75419a836fe47ab6793623e6-Paper-Conference.pdf}.

\bibitem[Ehsani et~al.(2024)Ehsani, Gupta, Hendrix, Salvador, Weihs, Zeng, Singh, Kim, Han, Herrasti, Krishna, Schwenk, VanderBilt, and Kembhavi]{Ehsani_2024_CVPR}
Kiana Ehsani, Tanmay Gupta, Rose Hendrix, Jordi Salvador, Luca Weihs, Kuo-Hao Zeng, Kunal~Pratap Singh, Yejin Kim, Winson Han, Alvaro Herrasti, Ranjay Krishna, Dustin Schwenk, Eli VanderBilt, and Aniruddha Kembhavi.
\newblock Spoc: Imitating shortest paths in simulation enables effective navigation and manipulation in the real world.
\newblock In \emph{Proceedings of the IEEE/CVF Conference on Computer Vision and Pattern Recognition}, pp.\  16238--16250, 2024.

\bibitem[Graves(2012)]{graves2012long}
Alex Graves.
\newblock Long short-term memory.
\newblock \emph{Supervised sequence labelling with recurrent neural networks}, pp.\  37--45, 2012.

\bibitem[Hirose et~al.(2025)Hirose, Glossop, Sridhar, Mees, and Levine]{pmlr-v270-hirose25b}
Noriaki Hirose, Catherine Glossop, Ajay Sridhar, Oier Mees, and Sergey Levine.
\newblock Lelan: Learning a language-conditioned navigation policy from in-the-wild video.
\newblock In Pulkit Agrawal, Oliver Kroemer, and Wolfram Burgard (eds.), \emph{Proceedings of The 8th Conference on Robot Learning}, volume 270 of \emph{Proceedings of Machine Learning Research}, pp.\  666--688. PMLR, 06--09 Nov 2025.
\newblock URL \url{https://proceedings.mlr.press/v270/hirose25b.html}.

\bibitem[Hu et~al.(2022)Hu, Shen, Wallis, Allen-Zhu, Li, Wang, Wang, and Chen]{hu2022lora}
Edward~J Hu, Yelong Shen, Phillip Wallis, Zeyuan Allen-Zhu, Yuanzhi Li, Shean Wang, Lu~Wang, and Weizhu Chen.
\newblock Lo{RA}: Low-rank adaptation of large language models.
\newblock In \emph{International Conference on Learning Representations}, 2022.
\newblock URL \url{https://openreview.net/forum?id=nZeVKeeFYf9}.

\bibitem[Huang et~al.(2023)Huang, Batra, Rai, and Szot]{SkillTransformer}
Xiaoyu Huang, Dhruv Batra, Akshara Rai, and Andrew Szot.
\newblock Skill transformer: A monolithic policy for mobile manipulation.
\newblock In \emph{2023 IEEE/CVF International Conference on Computer Vision (ICCV)}, pp.\  10818--10828, 2023.
\newblock \doi{10.1109/ICCV51070.2023.00996}.

\bibitem[Intelligence et~al.(2025)Intelligence, Black, Brown, Darpinian, Dhabalia, Driess, Esmail, Equi, Finn, Fusai, Galliker, Ghosh, Groom, Hausman, Ichter, Jakubczak, Jones, Ke, LeBlanc, Levine, Li-Bell, Mothukuri, Nair, Pertsch, Ren, Shi, Smith, Springenberg, Stachowicz, Tanner, Vuong, Walke, Walling, Wang, Yu, and Zhilinsky]{pi05}
Physical Intelligence, Kevin Black, Noah Brown, James Darpinian, Karan Dhabalia, Danny Driess, Adnan Esmail, Michael Equi, Chelsea Finn, Niccolo Fusai, Manuel~Y. Galliker, Dibya Ghosh, Lachy Groom, Karol Hausman, Brian Ichter, Szymon Jakubczak, Tim Jones, Liyiming Ke, Devin LeBlanc, Sergey Levine, Adrian Li-Bell, Mohith Mothukuri, Suraj Nair, Karl Pertsch, Allen~Z. Ren, Lucy~Xiaoyang Shi, Laura Smith, Jost~Tobias Springenberg, Kyle Stachowicz, James Tanner, Quan Vuong, Homer Walke, Anna Walling, Haohuan Wang, Lili Yu, and Ury Zhilinsky.
\newblock $\pi_{0.5}$: a vision-language-action model with open-world generalization, 2025.
\newblock URL \url{https://arxiv.org/abs/2504.16054}.

\bibitem[Li et~al.(2020)Li, Xia, Mart{\'\i}n-Mart{\'\i}n, and Savarese]{pmlr-v100-li20a}
Chengshu Li, Fei Xia, Roberto Mart{\'\i}n-Mart{\'\i}n, and Silvio Savarese.
\newblock Hrl4in: Hierarchical reinforcement learning for interactive navigation with mobile manipulators.
\newblock In \emph{Proceedings of the Conference on Robot Learning}, volume 100, pp.\  603--616. PMLR, 2020.

\bibitem[Lin et~al.(2026)Lin, Yeh, Su, Lin, Chen, and Hsu]{lin2026affordance}
Tzu-Jung Lin, Jia-Fong Yeh, Hung-Ting Su, Chung-Yi Lin, Yi-Ting Chen, and Winston~H Hsu.
\newblock Affordance-guided coarse-to-fine exploration for base placement in open-vocabulary mobile manipulation.
\newblock In \emph{Proceedings of the AAAI Conference on Artificial Intelligence}, pp.\  18443--18451, 2026.

\bibitem[Liu et~al.(2024)Liu, Orru, Paxton, Shafiullah, and Pinto]{liu2024okrobot}
Peiqi Liu, Yaswanth Orru, Chris Paxton, Nur Muhammad~Mahi Shafiullah, and Lerrel Pinto.
\newblock Ok-robot: What really matters in integrating open-knowledge models for robotics.
\newblock \emph{arXiv preprint arXiv:2401.12202}, 2024.

\bibitem[Liu et~al.(2025)Liu, Wu, Li, Tan, Chen, Wang, Xu, Su, and Zhu]{liu2025rdt}
Songming Liu, Lingxuan Wu, Bangguo Li, Hengkai Tan, Huayu Chen, Zhengyi Wang, Ke~Xu, Hang Su, and Jun Zhu.
\newblock Rdt-1b: a diffusion foundation model for bimanual manipulation.
\newblock In \emph{International Conference on Learning Representations}, volume 2025, pp.\  29982--30009, 2025.

\bibitem[Loshchilov \& Hutter(2017)Loshchilov and Hutter]{loshchilov2017decoupled}
Ilya Loshchilov and Frank Hutter.
\newblock Decoupled weight decay regularization.
\newblock \emph{arXiv preprint arXiv:1711.05101}, 2017.

\bibitem[Makhal \& Goins(2017)Makhal and Goins]{Reuleaux2017}
Abhijit Makhal and Alex~K. Goins.
\newblock Reuleaux: Robot base placement by reachability analysis.
\newblock \emph{arXiv preprint arXiv:1710.01328}, 2017.

\bibitem[Naik et~al.(2024)Naik, Kalkan, and Krüger]{PreGraspApproaching}
Lakshadeep Naik, Sinan Kalkan, and Norbert Krüger.
\newblock Pre-grasp approaching on mobile robots: A pre-active layered approach.
\newblock \emph{IEEE Robotics and Automation Letters}, 9\penalty0 (3):\penalty0 2606--2613, 2024.
\newblock \doi{10.1109/LRA.2024.3358077}.

\bibitem[Nasiriany et~al.(2026)Nasiriany, Nasiriany, Maddukuri, and Zhu]{robocasa365}
Soroush Nasiriany, Sepehr Nasiriany, Abhiram Maddukuri, and Yuke Zhu.
\newblock Robocasa365: A large-scale simulation framework for training and benchmarking generalist robots.
\newblock In \emph{International Conference on Learning Representations (ICLR)}, 2026.

\bibitem[{OpenAI}(2026)]{openai2026gpt61sol}
{OpenAI}.
\newblock {GPT-6.1 Sol}.
\newblock \url{https://developers.openai.com/api/docs/models/gpt-6.1-sol}, 2026.
\newblock Accessed: November 10, 2026.

\bibitem[Qi et~al.(2017)Qi, Yi, Su, and Guibas]{NIPS2017_d8bf84be}
Charles~Ruizhongtai Qi, Li~Yi, Hao Su, and Leonidas Guibas.
\newblock Pointnet++: Deep hierarchical feature learning on point sets in a metric space.
\newblock In I.~Guyon, U.~Von Luxburg, S.~Bengio, H.~Wallach, R.~Fergus, S.~Vishwanathan, and R.~Garnett (eds.), \emph{Advances in Neural Information Processing Systems}, volume~30. Curran Associates, Inc., 2017.
\newblock URL \url{https://proceedings.neurips.cc/paper_files/paper/2017/file/d8bf84be3800d12f74d8b05e9b89836f-Paper.pdf}.

\bibitem[{Qwen Team}(2026)]{qwen3.5}
{Qwen Team}.
\newblock {Qwen3.5}: Towards native multimodal agents, February 2026.
\newblock URL \url{https://qwen.ai/blog?id=qwen3.5}.

\bibitem[Rosen et~al.(2023)Rosen, James, Orozco, Gupta, Merlin, Tellex, and Konidaris]{pmlr-v229-rosen23a}
Eric Rosen, Steven James, Sergio Orozco, Vedant Gupta, Max Merlin, Stefanie Tellex, and George Konidaris.
\newblock Synthesizing navigation abstractions for planning with portable manipulation skills.
\newblock In \emph{Proceedings of The 7th Conference on Robot Learning}, volume 229, pp.\  2278--2287. PMLR, 2023.

\bibitem[Shao et~al.(2024)Shao, Cao, Ding, Wang, Gu, and Chen]{Shao2024MoMaPos}
Beichen Shao, Nieqing Cao, Yan Ding, Xingchen Wang, Fuqiang Gu, and Chao Chen.
\newblock Moma-pos: An efficient object-kinematic-aware base placement optimization framework for mobile manipulation.
\newblock \emph{arXiv preprint arXiv:2403.19940}, 2024.

\bibitem[Sun et~al.(2022)Sun, Orbik, Devin, Yang, Gupta, Berseth, and Levine]{pmlr-v164-sun22a}
Charles Sun, J{\c{e}}drzej Orbik, Coline~Manon Devin, Brian~H. Yang, Abhishek Gupta, Glen Berseth, and Sergey Levine.
\newblock Fully autonomous real-world reinforcement learning with applications to mobile manipulation.
\newblock In \emph{Proceedings of the 5th Conference on Robot Learning}, volume 164, pp.\  308--319. PMLR, 2022.

\bibitem[Tao et~al.(2025)Tao, Xiang, Shukla, Qin, Hinrichsen, Yuan, Bao, Lin, Liu, kai Chan, Gao, Li, Mu, Xiao, Gurha, Rajesh, Choi, Chen, Huang, Calandra, Chen, Luo, and Su]{taomaniskill3}
Stone Tao, Fanbo Xiang, Arth Shukla, Yuzhe Qin, Xander Hinrichsen, Xiaodi Yuan, Chen Bao, Xinsong Lin, Yulin Liu, Tse kai Chan, Yuan Gao, Xuanlin Li, Tongzhou Mu, Nan Xiao, Arnav Gurha, Viswesh~Nagaswamy Rajesh, Yong~Woo Choi, Yen-Ru Chen, Zhiao Huang, Roberto Calandra, Rui Chen, Shan Luo, and Hao Su.
\newblock Maniskill3: Gpu parallelized robotics simulation and rendering for generalizable embodied ai.
\newblock \emph{Robotics: Science and Systems}, 2025.

\bibitem[Team et~al.(2026)Team, Guo, Jin, Li, Li, Li, Liu, Peng, Qin, Su, et~al.]{team2026xiaomi}
Xiaomi~Robotics Team, Jun Guo, Piaopiao Jin, Jason Li, Peiyan Li, Yingyan Li, Futeng Liu, Wanli Peng, Optimus Qin, Yifei Su, et~al.
\newblock Xiaomi-robotics-1: Scaling vision-language-action models with over 100k hours of real-world trajectories.
\newblock \emph{arXiv preprint arXiv:2607.15330}, 2026.

\bibitem[Todorov et~al.(2012)Todorov, Erez, and Tassa]{todorov2012mujoco}
Emanuel Todorov, Tom Erez, and Yuval Tassa.
\newblock Mujoco: A physics engine for model-based control.
\newblock In \emph{2012 IEEE/RSJ International Conference on Intelligent Robots and Systems}, pp.\  5026--5033. IEEE, 2012.
\newblock \doi{10.1109/IROS.2012.6386109}.

\bibitem[Togai(1986)]{togai1986application}
Masaki Togai.
\newblock An application of the singular value decomposition to manipulability and sensitivity of industrial robots.
\newblock \emph{Siam journal on algebraic discrete methods}, 7\penalty0 (2):\penalty0 315--320, 1986.

\bibitem[Uppal et~al.(2024)Uppal, Agarwal, Xiong, Shaw, and Pathak]{Uppal_2024_CVPR}
Shagun Uppal, Ananye Agarwal, Haoyu Xiong, Kenneth Shaw, and Deepak Pathak.
\newblock Spin: Simultaneous perception interaction and navigation.
\newblock In \emph{Proceedings of the IEEE/CVF Conference on Computer Vision and Pattern Recognition}, pp.\  18133--18142, 2024.

\bibitem[Wong et~al.(2022)Wong, Tung, Kurenkov, Mandlekar, Fei-Fei, Savarese, and Mart{\'\i}n-Mart{\'\i}n]{pmlr-v164-wong22a}
Josiah Wong, Albert Tung, Andrey Kurenkov, Ajay Mandlekar, Li~Fei-Fei, Silvio Savarese, and Roberto Mart{\'\i}n-Mart{\'\i}n.
\newblock Error-aware imitation learning from teleoperation data for mobile manipulation.
\newblock In \emph{Proceedings of the 5th Conference on Robot Learning}, volume 164, pp.\  1367--1378. PMLR, 2022.

\bibitem[Wu et~al.(2025)Wu, Ma, Xu, Yin, Liang, Wang, Lu, and Yan]{pmlr-v305-wu25c}
Zhenyu Wu, Angyuan Ma, Xiuwei Xu, Hang Yin, Yinan Liang, Ziwei Wang, Jiwen Lu, and Haibin Yan.
\newblock Moto: A zero-shot plug-in interaction-aware navigation for general mobile manipulation.
\newblock In \emph{Proceedings of The 9th Conference on Robot Learning}, volume 305, pp.\  2933--2948. PMLR, 2025.

\bibitem[Xu et~al.(2022)Xu, Cai, He, Lin, and Zhang]{xu2022fast}
Wei Xu, Yixi Cai, Dongjiao He, Jiarong Lin, and Fu~Zhang.
\newblock Fast-lio2: Fast direct lidar-inertial odometry.
\newblock \emph{IEEE Transactions on Robotics}, 38\penalty0 (4):\penalty0 2053--2073, 2022.

\bibitem[Yang et~al.(2025)Yang, Huang, Vu, Bajracharya, Antonova, and Bohg]{yang2025mobi}
Jingyun Yang, Isabella Huang, Brandon Vu, Max Bajracharya, Rika Antonova, and Jeannette Bohg.
\newblock Mobi-$\pi$: Mobilizing your robot learning policy.
\newblock In \emph{Conference on Robot Learning}, pp.\  3516--3536. PMLR, 2025.

\bibitem[Yenamandra et~al.(2023)Yenamandra, Ramachandran, Yadav, Wang, Khanna, Gervet, Yang, Jain, Clegg, Turner, Kira, Savva, Chang, Chaplot, Batra, Mottaghi, Bisk, and Paxton]{pmlr-v229-yenamandra23a}
Sriram Yenamandra, Arun Ramachandran, Karmesh Yadav, Austin~S. Wang, Mukul Khanna, Theophile Gervet, Tsung-Yen Yang, Vidhi Jain, Alexander Clegg, John~M. Turner, Zsolt Kira, Manolis Savva, Angel~X. Chang, Devendra~Singh Chaplot, Dhruv Batra, Roozbeh Mottaghi, Yonatan Bisk, and Chris Paxton.
\newblock Homerobot: Open-vocabulary mobile manipulation.
\newblock In Jie Tan, Marc Toussaint, and Kourosh Darvish (eds.), \emph{Proceedings of The 7th Conference on Robot Learning}, volume 229 of \emph{Proceedings of Machine Learning Research}, pp.\  1975--2011. PMLR, 06--09 Nov 2023.
\newblock URL \url{https://proceedings.mlr.press/v229/yenamandra23a.html}.

\bibitem[Yokoyama et~al.(2024)Yokoyama, Ha, Batra, Wang, and Bucher]{yokoyama2024vlfm}
Naoki Yokoyama, Sehoon Ha, Dhruv Batra, Jiuguang Wang, and Bernadette Bucher.
\newblock Vlfm: Vision-language frontier maps for zero-shot semantic navigation.
\newblock In \emph{2024 IEEE International Conference on Robotics and Automation (ICRA)}, pp.\  42--48. IEEE, 2024.

\bibitem[Yoshikawa(1985)]{yoshikawa1985manipulability}
Tsuneo Yoshikawa.
\newblock Manipulability of robotic mechanisms.
\newblock \emph{The international journal of Robotics Research}, 4\penalty0 (2):\penalty0 3--9, 1985.

\bibitem[Zhang et~al.(2024{\natexlab{a}})Zhang, Qin, Sun, Pan, Liu, Li, and Zhao]{ZHANG2024104644}
Chenyu Zhang, Haohao Qin, Shiying Sun, Yi~Pan, Kuan Liu, Tao Li, and Xiaoguang Zhao.
\newblock Jpmdp: Joint base placement and multi-configuration path planning for 3d surface disinfection with a uv-c robotic system.
\newblock \emph{Robotics and Autonomous Systems}, 174:\penalty0 104644, 2024{\natexlab{a}}.
\newblock ISSN 0921-8890.
\newblock \doi{https://doi.org/10.1016/j.robot.2024.104644}.
\newblock URL \url{https://www.sciencedirect.com/science/article/pii/S0921889024000277}.

\bibitem[Zhang et~al.(2023)Zhang, Mi, and Zhang]{Zhang2023BPO}
Huiwen Zhang, Kai Mi, and Zhijun Zhang.
\newblock Base placement optimization for coverage mobile manipulation tasks.
\newblock \emph{arXiv preprint arXiv:2304.08246}, 2023.

\bibitem[Zhang et~al.(2024{\natexlab{b}})Zhang, Wang, Xu, Zhou, Hong, Fang, Wu, Zhang, and Wang]{zhang2024navid}
Jiazhao Zhang, Kunyu Wang, Rongtao Xu, Gengze Zhou, Yicong Hong, Xiaomeng Fang, Qi~Wu, Zhizheng Zhang, and He~Wang.
\newblock Navid: Video-based vlm plans the next step for vision-and-language navigation.
\newblock \emph{Robotics: Science and Systems(RSS)}, 2024{\natexlab{b}}.

\bibitem[Zhang et~al.(2025)Zhang, Gao, Wu, Liu, Wang, Wang, Zhao, Ding, and Li]{MoMaKitchen}
Pingrui Zhang, Xianqiang Gao, Yuhan Wu, Kehui Liu, Dong Wang, Zhigang Wang, Bin Zhao, Yan Ding, and Xuelong Li.
\newblock Moma-kitchen: A 100k+ benchmark for affordance-grounded last-mile navigation in mobile manipulation.
\newblock In \emph{Proceedings of the IEEE/CVF International Conference on Computer Vision (ICCV)}, pp.\  6315--6326, October 2025.

\bibitem[Zhao et~al.(2023)Zhao, Kumar, Levine, and Finn]{Zhao-RSS-23}
Tony~Z. Zhao, Vikash Kumar, Sergey Levine, and Chelsea Finn.
\newblock {Learning Fine-Grained Bimanual Manipulation with Low-Cost Hardware}.
\newblock In \emph{Proceedings of Robotics: Science and Systems}, Daegu, Republic of Korea, July 2023.
\newblock \doi{10.15607/RSS.2023.XIX.016}.

\bibitem[Zhu et~al.(2020)Zhu, Wong, Mandlekar, Mart{\'\i}n-Mart{\'\i}n, Joshi, Lin, Maddukuri, Nasiriany, and Zhu]{zhu2020robosuite}
Yuke Zhu, Josiah Wong, Ajay Mandlekar, Roberto Mart{\'\i}n-Mart{\'\i}n, Abhishek Joshi, Kevin Lin, Abhiram Maddukuri, Soroush Nasiriany, and Yifeng Zhu.
\newblock robosuite: A modular simulation framework and benchmark for robot learning.
\newblock \emph{arXiv preprint arXiv:2009.12293}, 2020.

\end{thebibliography}
\bibliographystyle{iclr2027_conference}

\clearpage
\appendix
% Appendix body: input after the main bibliography and \appendix.
\section{RoboCasa Evaluation Tasks}
\label{app:robocasa_tasks}

We evaluate 25 RoboCasa task classes, comprising 15 seen and
10 unseen tasks, as detailed in Table~\ref{tab:robocasa_tasks}. These tasks cover diverse kitchen manipulation
interactions, including articulated-object operations such as
opening, closing, sliding, and turning, as well as pick-and-place
operations involving different objects and source--target locations.
The unseen split further includes tasks that share objects or
interaction structures with seen tasks but differ in the manipulated
component, action, or transfer direction. Examples include opening
a refrigerator drawer versus opening its door, sliding an oven rack
versus opening the oven door, and reversing the transfer direction
between the counter and sink. This task selection allows us to
evaluate whether standing selection generalizes beyond the exact
task classes encountered in the seen split.

\begin{table}[t]
    \centering
    \caption{Task classes used in the seen and unseen evaluation splits.}
    \label{tab:robocasa_tasks}
    \small
    \setlength{\tabcolsep}{12pt}
    \begin{tabular}{ll}
        \toprule
        \textbf{Seen Tasks (15)} & \textbf{Unseen Tasks (10)} \\
        \midrule
        \texttt{CloseMicrowave} & \texttt{OpenToasterOvenDoor} \\
        \texttt{CloseDrawer} & \texttt{OpenFridgeDrawer} \\
        \texttt{CloseDishwasher} & \texttt{PickPlaceCounterToStandMixer} \\
        \texttt{OpenCabinet} & \texttt{PickPlaceFridgeShelfToDrawer} \\
        \texttt{OpenFridge} & \texttt{SlideOvenRack} \\
        \texttt{OpenOven} & \texttt{CloseToasterOvenDoor} \\
        \texttt{PickPlaceCounterToCabinet} & \texttt{SlideToasterOvenRack} \\
        \texttt{PickPlaceCounterToDrawer} & \texttt{CloseStandMixerHead} \\
        \texttt{PickPlaceCounterToMicrowave} & \texttt{PickPlaceSinkToCounter} \\
        \texttt{PickPlaceCounterToSink} & \texttt{TurnOnToaster} \\
        \texttt{PickPlaceStoveToCounter} & \\
        \texttt{CloseBlenderLid} & \\
        \texttt{CoffeeSetupMug} & \\
        \texttt{SlideDishwasherRack} & \\
        \texttt{TurnOnSinkFaucet} & \\
        \bottomrule
    \end{tabular}
\end{table}

\section{Controlled Evaluation of Arm-Feasibility Cost}
\label{app:controlled_feasibility}

\subsection{Motivation and Scope}
\label{app:arm_feasibility_scope}

Experiments in the main paper evaluate downstream task success after terminal standing selection. However, task success conflates arm-motion feasibility with object appearance, viewpoint variation, language grounding, and the policy training distribution. We therefore conduct a controlled study without visual or language inputs to examine whether trajectory-level arm-feasibility cost is directly associated with policy tracking error when holding the commanded Cartesian motion and training protocol fixed.

This controlled analysis connects to the standing-selection objective in the main paper:
\begin{equation}
    a^{*}=\arg\max_{a\in SE(2)}\mathcal{J}(\pi \mid o,\tau,a,q_{0}),
    \label{eq:supp_formulation}
\end{equation}
where different standings induce different execution conditions for the fixed manipulation policy. Rather than evaluating the full task-level objective $\mathcal{J}$, this section isolates the arm-motion component to test whether feasibility cost correlates with policy tracking degradation under identical task demands.

This analysis complements the main-paper task-success evaluations by isolating policy tracking fidelity under controlled initial arm configurations, rather than measuring end-to-end interaction success for a pre-trained vision--language--action policy.

\subsection{Controlled Trajectory Corpus}
\label{app:arm_feasibility_data}

We construct a controlled trajectory corpus using a 7-DoF Franka Emika Panda arm simulated in robosuite/MuJoCo~\cite{zhu2020robosuite, todorov2012mujoco}. To remove visual and semantic confounders, all trajectories execute the same $15$\,cm Cartesian straight-line motion at $20$\,Hz for $160$ control steps, varying only the initial arm configuration. Candidate initial configurations are sampled from a fixed offline arm-configuration prior and evaluated via an $80$-step open-loop preview. The preview assigns a trajectory-level arm-feasibility cost based on local Cartesian dexterity, Jacobian conditioning, joint-rate demand, and tracking error. This cost is used solely to construct evaluation strata and is never provided to the learned policies.

We form two strata from the generated corpus: $80$ trajectories from the lowest-cost quartile and $80$ trajectories from a feasible, moderately high-cost band. The high-cost stratum is filtered to exclude non-executable previews, focusing the comparison on feasible yet kinematically unfavorable conditions rather than trivial execution failures. Because both strata are sub-sampled from a single corpus rather than generated via randomized intervention, they serve as controlled evaluation cohorts rather than a standalone causal comparison.

\subsection{Behavior-Cloning Protocol}
\label{app:arm_feasibility_bc}

To examine whether cost-dependent tracking degradation persists across diverse policy architectures, we evaluate four behavior-cloning models trained on the same mixture of low- and high-cost trajectories: an LSTM~\cite{graves2012long}, Action Chunking with Transformers (ACT)~\cite{Zhao-RSS-23}, a transformer-based diffusion policy (DiT)~\cite{liu2025rdt}, and a conditional flow-matching transformer~\cite{black2025pi0}. Each policy observes a history of $16$ joint configurations and predicts the next $8$ stepwise joint increments. Crucially, the policies receive neither cost-stratum labels nor dexterity- or Jacobian-derived features, ensuring that tracking differences arise without explicit cost supervision.

For each of three random seeds, trajectories within each stratum are partitioned into training and held-out validation splits. Checkpoints are selected by the lowest validation loss on the mixed-stratum set under an identical training protocol across all architectures. We then evaluate task-space tracking performance separately on the low- and high-cost strata without introducing visual inputs, language grounding, or cost cues.

\begin{figure}[t]
    \centering
    \includegraphics[width=\textwidth]{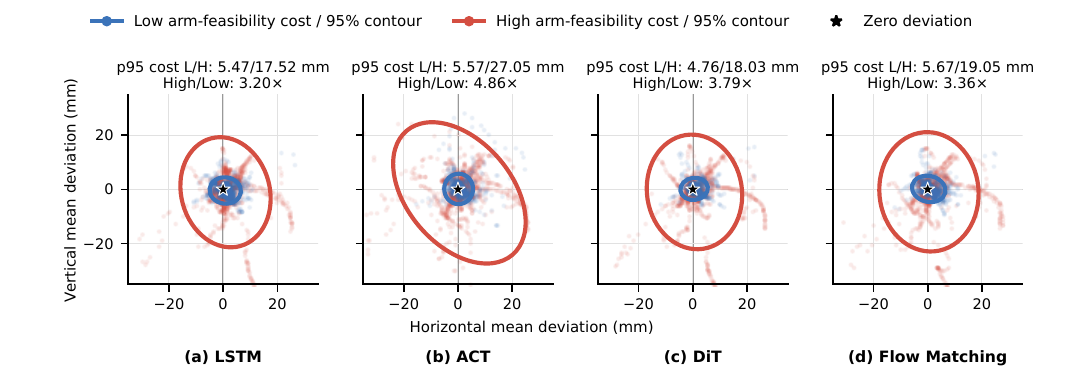}
    \caption{\textbf{Policy tracking under low and high arm-feasibility cost.}
    Points denote mean cross-track deviations over $8$-step predicted chunks,
    projected onto the plane normal to the commanded Cartesian motion. Ellipses
    show empirical 95\% contours, and annotations report p95 deviation with
    high/low ratios. High-cost trajectories produce larger tail deviation across
    all four policies.}
    \label{fig:arm_cost_four_policy}
\end{figure}

\subsection{Task-Space Post-Hoc Evaluation}
\label{app:arm_feasibility_metric}

We map predicted joint increments to task-space end-effector positions using forward kinematics at the \texttt{gripper0\_right\_grip\_site} frame. Let $\mathbf{u}$ denote the unit vector along the commanded Cartesian trajectory, $\mathbf{p}_0$ its origin, and $\hat{\mathbf{p}}_t$ the predicted end-effector position at future step $t$. The cross-track error component is
\begin{equation}
    \boldsymbol{\ell}_t =
    \left(\mathbf{I}-\mathbf{u}\mathbf{u}^{\top}\right)
    \left(\hat{\mathbf{p}}_t-\mathbf{p}_0\right).
\end{equation}
For a prediction window $w$, the scalar trajectory deviation is
\begin{equation}
    d_w = \frac{1}{8}\sum_{t=1}^{8}
    \left\|\boldsymbol{\ell}_t\right\|_2.
\end{equation}
We compute the 95th percentile of $d_w$ independently for each seed and report the mean across the three seeds. Thus, the reported p95 metric captures tail deviation over the predicted trajectory chunk rather than simple endpoint error.

Fig.~\ref{fig:arm_cost_four_policy} demonstrates consistent cost-dependent degradation: across all four architectures, the high-cost p95 trajectory deviation is $3.20$--$4.86\times$ that of the low-cost stratum. This degradation also appears in final end-effector errors, although the ranking among architectures shifts after joint-to-task-space mapping. Specifically, DiT achieves the lowest high-cost mean final error, whereas ACT exhibits the largest high-cost tail error. This discrepancy indicates that aggregate joint-space validation loss fails to capture policy sensitivity to unfavorable arm-motion conditions.

The consistent increase in task-space tail error across diverse policy families supports using trajectory-level arm-feasibility cost as an informative standing-refinement signal. While this controlled study confirms a strong association between initial arm feasibility and Cartesian tracking accuracy in the absence of perception, it does not claim an isolated causal link to end-to-end task completion. System-level efficacy is directly established by the task-success and reward-ablation experiments in the main paper.

\section{VQA-Based Standing Supervision}
\label{app:vqa_supervision}

\begin{figure}[t]
    \centering
    \includegraphics[width=\textwidth]{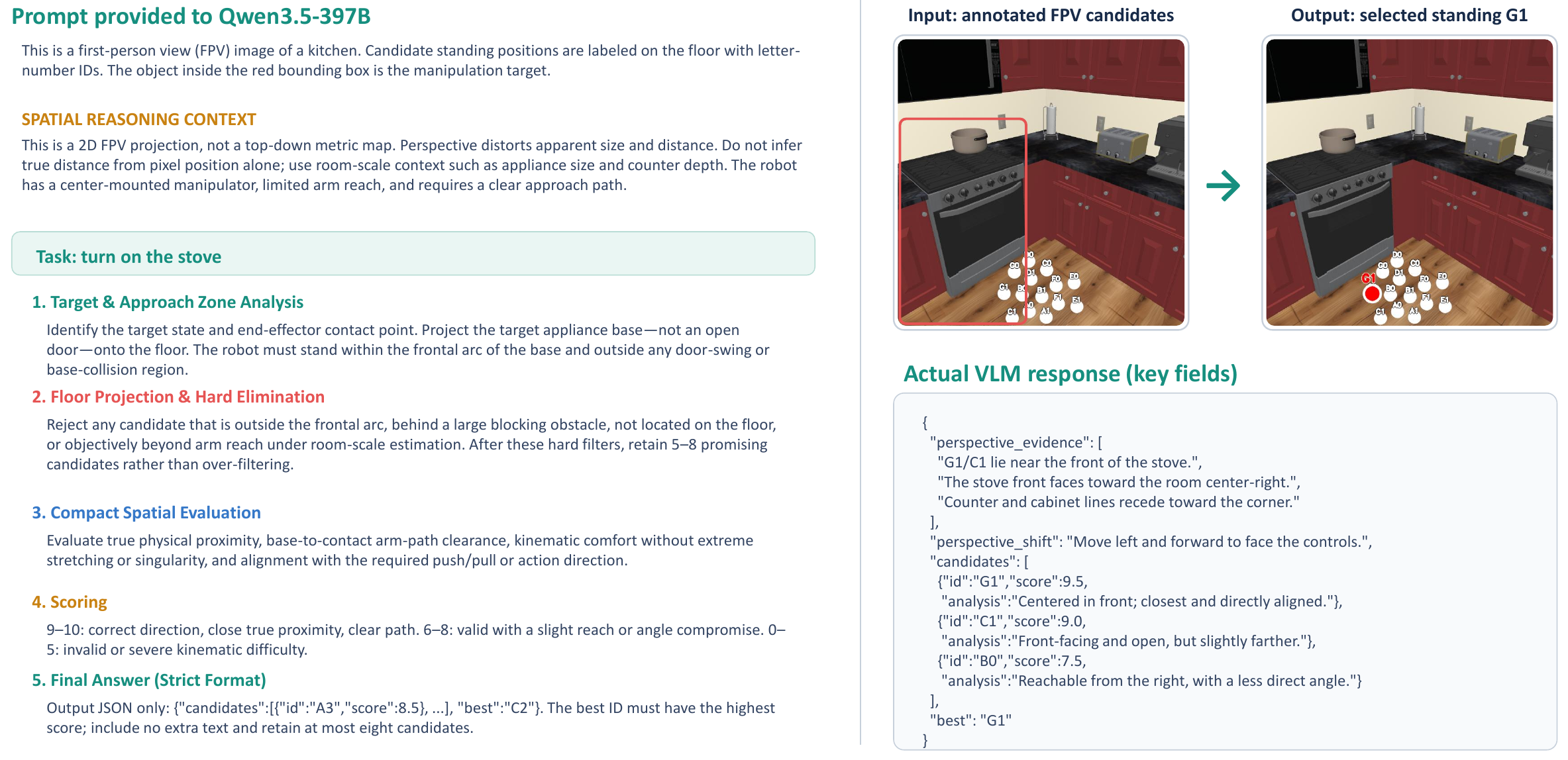}
    \caption{\textbf{Prompt and representative VQA response for offline Stage-I standing supervision.}
    The prompt clarifies that the image is a first-person observation rather than a top-down metric map, defines target-facing approach constraints, and asks the VLM to rank candidate floor locations using visual-semantic and coarse geometric cues.
    The right panel shows the annotated input, the selected marker, and the corresponding VLM response for one example; candidate identifiers and scores are preserved.
    VQA is restricted to offline Stage-I target generation.}
    \label{fig:vqa_supervision}
\end{figure}

StandReady employs visual question answering (VQA) exclusively to construct Stage-I training targets. For each training observation $o$ and manipulation instruction $\tau$, we project a target-conditioned set of candidate standing markers onto the visible floor and query Qwen3.5-397B~\cite{qwen3.5} to rank them from the robot's first-person perspective. The selected marker provides an initial visual-semantic standing prior, which is subsequently refined based on manipulation feasibility. Crucially, the VLM, visual markers, and VQA prompts operate strictly offline during target construction and are omitted at deployment.

\paragraph{Task coverage and zero-shot multimodal alignment.}
To evaluate whether this semantic prior generalizes without exhaustive per-task querying, offline VQA annotations were collected exclusively on an initial subset of five canonical atomic manipulation tasks---\texttt{OpenCabinet}, \texttt{CloseDrawer}, \texttt{TurnOnSinkFaucet}, \texttt{TurnOnMicrowave}, and \texttt{TurnOnStove}---encompassing representative interaction modalities (hinged opening, prismatic sliding, and rotary/button fixture controls across sinks, microwaves, and stoves) across approximately 100K observations from 2,000 RoboCasa scenes. 

Crucially, among our 15 seen evaluation tasks in Table~\ref{tab:robocasa_tasks}, only 3 tasks (\texttt{OpenCabinet}, \texttt{CloseDrawer}, and \texttt{TurnOnSinkFaucet}) directly overlap with this initial VQA annotation set. The remaining 12 seen tasks (such as pick-and-place tasks, \texttt{CloseMicrowave}, and appliance opening/closing) and all 10 novel unseen tasks received zero task-specific VQA supervision. Instead, the Stage-I model transfers its instruction-conditioned visual-semantic priors zero-shot across diverse manipulation instructions, establishing a coarse semantic basin that Stage-II refinement subsequently optimizes for embodiment-specific trajectory feasibility.

\paragraph{Task-conditioned candidate construction.}
The RGB-D observation provides the visible floor support and local scene geometry, while the instructed interaction target is highlighted in the image. Candidate markers are anchored to observed floor points in target-facing approach regions. The candidates span diverse approach directions, lateral offsets, and stand-off distances, preventing supervision from collapsing to the nearest visible floor point. We filter out non-floor points and kinematically incompatible regions prior to querying the VLM. Each retained marker possesses a unique identifier and a metric 3D floor coordinate, allowing the symbolic VQA response to be mapped back to the observed floor point cloud.

\paragraph{VQA ranking with coarse geometric constraints.}
The prompt provides the manipulation instruction, identifies the interaction target, and clarifies that the image is a first-person perspective view rather than an orthographic metric map. The VLM ranks candidate floor locations according to target-facing approach, proximity to the interaction region, visible clearance around the base, coarse reachability, and alignment with the required manipulation direction. Candidates that fall outside the approach cone, suffer from visual occlusion, or contradict the intended interaction are penalized or excluded. The response scores the viable candidates and outputs a single highest-scoring marker ID.

\paragraph{Projection to dense standing targets.}
Let $p^{\mathrm{VQA}}$ be the 3D floor location of the selected marker. We convert this sparse selection into an initial point-wise affordance target by applying a normalized spatial kernel over the observed floor point cloud:
\begin{equation}
    y^{(0)}(p_i)=K\!\left(\lVert p_i-p^{\mathrm{VQA}}\rVert_2\right),
    \qquad p_i\in\mathbf{P}_f,
\end{equation}
where $K(\cdot)$ monotonically decreases with planar distance over a bounded local support. This smooth target mitigates sensitivity to discrete marker spacing and minor viewpoint shifts compared to a one-hot label. The target base orientation is obtained by projecting the interaction-plane normal onto the ground plane, consistent with the standing affordance formulation in the main paper. We retain only responses whose selected marker ID resolves to valid candidate metadata.

\section{Implementation Details}
\label{app:implementation_details}

\paragraph{Predictor and input representation.}
We use the same standing affordance predictor in both training stages. Each observation is represented by an RGB global point cloud with \(16{,}384\) points and an observed-floor point cloud with \(8{,}192\) points. Two PointNet++ branches encode the global and floor point clouds into \(64\) latent tokens per branch. The \(32\) language-conditioned visual queries from the InstructBLIP Q-Former are \(768\)-dimensional and are projected, together with the point-cloud tokens, to a shared \(512\)-dimensional space. One cross-attention block conditions the global scene tokens on the instruction, and two subsequent blocks condition the floor tokens on the instruction-conditioned global tokens and the visual queries. We use eight attention heads and a dropout rate of \(0.1\). A feature-propagation decoder predicts, for every observed floor point, an affordance logit, a unit-normalized \((\cos\theta,\sin\theta)\) orientation vector, and an orientation-validity logit.

\paragraph{Manipulation feasibility validation.}
For each task, the validator uses a task-matched reference end-effector trajectory from fixed offline assets and a precomputed reachability and dexterity workspace for the robot platform in RoboCasa. The reference trajectory is subsampled to at most \(30\) waypoints while preserving the endpoint. For a candidate standing \(a\), reference waypoints are transformed into the candidate base frame and solved sequentially via damped least-squares inverse kinematics (IK).

Let \(q_a^t\) be the arm configuration at waypoint \(t\), and let \(J_v(q_a^t)\) and \(J(q_a^t)\) denote the translational and full geometric Jacobians, respectively. We compute local translational dexterity~\cite{yoshikawa1985manipulability} and singularity-related conditioning~\cite{togai1986application} as
\begin{equation}
\begin{gathered}
    D_t(a)
    =
    \sqrt{\det\!\left(J_v(q_a^t)J_v(q_a^t)^\top\right)}, \\
    \kappa_t(a)
    =
    \frac{\sigma_{\max}^t}
         {\max(\sigma_{\min}^t,\epsilon)},
\end{gathered}
\end{equation}
where \(\sigma_{\min}^t\) and \(\sigma_{\max}^t\) are the minimum and maximum singular values of the full geometric Jacobian \(J(q_a^t)\), and \(\epsilon\) prevents division by zero. Larger \(D_t\) indicates higher local translational dexterity, while larger \(\kappa_t\) signals ill-conditioning or singularity proximity.

The motion penalty comprises two components. The dexterity term \(C_{\mathrm{dex}}(a)\) is computed from normalized workspace dexterity queried along the reference trajectory, assigning higher weights to terminal waypoints to emphasize final manipulation posture. The risk term \(C_{\mathrm{risk}}(a)\) aggregates singularity conditioning, IK failures, positional residuals, and discontinuous joint jumps. Both terms are normalized such that larger values indicate less favorable motion conditions.

Reachability serves as a strict eligibility gate before reward computation. Let \(u_t^{\mathrm{ws}}(a)\in\{0,1\}\) indicate whether waypoint \(t\) lies within the precomputed reachable workspace. We compute
\begin{equation}
\begin{gathered}
    \rho_{\mathrm{traj}}(a)
    =
    \frac{1}{T}
    \sum_{t=1}^{T}u_t^{\mathrm{ws}}(a), \\
    \rho_{\mathrm{term}}(a)
    =
    \frac{1}{|\mathcal{T}_{\mathrm{term}}|}
    \sum_{t\in\mathcal{T}_{\mathrm{term}}}
    u_t^{\mathrm{ws}}(a).
\end{gathered}
\end{equation}
Here, \(\rho_{\mathrm{traj}}\) measures full-trajectory workspace coverage, while \(\rho_{\mathrm{term}}\) evaluates coverage over the terminal segment. A candidate is deemed trajectory-eligible only when the overall trajectory, terminal segment, and endpoint simultaneously satisfy reachability and IK-convergence criteria. This prevents favorable dexterity or base clearance from compensating for an unachievable trajectory segment.

For eligible candidates, the trajectory-level motion penalty is
\begin{equation}
    C_{\mathrm{motion}}(a)
    =
    0.7 C_{\mathrm{risk}}(a)
    +
    0.3 C_{\mathrm{dex}}(a),
\end{equation}
and the feasibility reward used in Stage-II refinement is
\begin{equation}
    S_{\mathrm{fea}}(a)
    =
    1
    -
    2C_{\mathrm{motion}}(a)
    -
    C_{\mathrm{base}}(a).
\end{equation}
Position-only damped IK uses at most \(60\) iterations with a \(2.5\,\mathrm{cm}\) positional tolerance. The base-footprint term \(C_{\mathrm{base}}\) is computed as a soft occupancy penalty from the observation depth map over the robot footprint. Thus, the validator balances trajectory-level arm dexterity with base clearance, using reachability gates to filter kinematically invalid candidates.

\paragraph{Standing refinement.}
Stage-II refinement constructs candidate standings around the current affordance prediction. The highest-scoring valid floor point is retained as the incumbent. The search additionally evaluates high-affordance floor points within \(2\,\mathrm{m}\), prioritizing candidates within \(0.5\,\mathrm{m}\) of the incumbent and allocating at most one quarter of the \(32\)-point search budget to farther locations. Points with predicted affordance below \(0.05\) are excluded.

Each candidate standing pairs a sampled floor location with its model-predicted yaw. The reference trajectory is transformed into the candidate base frame using this full \(SE(2)\) pose, evaluating trajectory eligibility, terminal eligibility, and feasibility costs under the predicted heading. Predicted affordance scores define candidate sampling support and do not enter the feasibility reward.

A trajectory-eligible proposal replaces the incumbent if the incumbent fails eligibility checks. If the incumbent is already eligible, a proposal is accepted only when it strictly improves \(S_{\mathrm{fea}}\). The planar location of the accepted candidate provides a Gaussian refinement target (\(\sigma=0.15\,\mathrm{m}\)) to update standing affordance supervision for that round. If no eligible proposal outperforms the incumbent, supervision remains unchanged.

The orientation target remains the geometrically generated task-facing yaw label. This label supervises the orientation head, while feasibility validation uses the candidate's predicted yaw. The refinement module thus updates the training targets without requiring ground-truth orientation at test time.

\paragraph{Optimization and inference.}
Stage-I is trained for \(10\) epochs with AdamW~\cite{loshchilov2017decoupled}, a batch size of \(24\), two-step gradient accumulation, an initial learning rate of \(4\times10^{-4}\), weight decay of \(10^{-4}\), one warm-up epoch, cosine decay to \(10^{-6}\), and gradient clipping at \(1.0\). Its loss is
\begin{equation}
    \mathcal{L}_{\mathrm{I}}
    =
    \mathcal{L}_{\mathrm{aff}}
    +
    0.2\mathcal{L}_{\mathrm{valid}}
    +
    \mathcal{L}_{\mathrm{yaw}},
\end{equation}
where \(\mathcal{L}_{\mathrm{aff}}\) is Smooth-\(L_1\) loss on point-wise affordance, \(\mathcal{L}_{\mathrm{valid}}\) is binary cross-entropy on orientation validity, and \(\mathcal{L}_{\mathrm{yaw}}\) is cosine loss on the unit orientation vector.

Stage-II is initialized from the best Stage-I checkpoint and trained for \(12\) epochs with a batch size of \(20\) and four-step gradient accumulation. The predictor learning rate is \(4.77\times10^{-5}\). We adapt only the Q-Former cross-attention query, key, and value projections using LoRA~\cite{hu2022lora} (rank \(8\), scale \(16\), dropout \(0.05\), learning rate \(10^{-5}\)), leaving the vision encoder and remaining Q-Former parameters frozen. Stage-II loss retains the same three terms with loss weights \(1.0\), \(0.03\), and \(0.2\) for affordance, orientation validity, and yaw, respectively. Training uses \(500\) warm-up steps followed by cosine decay over \(16{,}300\) updates, weight decay of \(10^{-4}\), gradient clipping at \(1.0\), and random seed \(42\).

At inference, the model predicts the highest-scoring valid floor point and its associated yaw in a single forward pass. Standing selection requires no VQA queries, candidate rendering, reference trajectories, workspace lookups, IK feasibility evaluations, base occupancy checks, or downstream policy rollouts.

\section{Sensitivity Analysis of Stage-II Refinement}
\label{app:sensitivity}

To examine the sensitivity of Stage-II refinement to its key hyperparameters, we conduct controlled sweeps on a 5-task subset of the RoboCasa365 Seen split evaluated in the main results (Sec.~4.1 and~4.3)---namely, \texttt{CloseMicrowave}, \texttt{OpenFridge}, \texttt{SlideDishwasherRack}, \texttt{PickPlaceCounterToDrawer}, and \texttt{PickPlaceStoveToCounter}---spanning articulated interactions and pick-and-place tasks. All sweeps use the Panda arm and evaluate closed-loop execution across the fixed RoboCasa test scenes (250 test rollouts in total). In this 5-task setup, the default configuration runs for $k=8$ refinement rounds with a candidate budget of $N=32$ per round, an outer search radius of $2.0\,\mathrm{m}$ (near radius $0.5\,\mathrm{m}$), a risk-to-dexterity weight ratio of $0.7{:}0.3$ in $C_{\mathrm{motion}}$, and a base-footprint penalty weight of $\lambda_b = 1.0$. Table~\ref{tab:refinement_sensitivity} reports the mean offline feasibility reward of the top-1 predicted pose (\emph{Avg.\ $S_{\mathrm{fea}}$}) on a fixed evaluation set, the per-step relative wall-clock refinement time (\emph{Rel.\ step time}), and closed-loop rollout success rates on representative settings ($\star$).

\begin{table}[t]
  \centering
  \small
  \caption{\textbf{Sensitivity analysis of Stage-II refinement hyperparameters across five categories} (evaluated on the 5-task RoboCasa Seen Panda subset across 250 test rollouts). The default setting uses candidate budget $N = 32$, refinement rounds $k = 8$, outer search radius 2.0\,m (near radius 0.5\,m), motion risk-to-dexterity ratio 0.7:0.3, and base-footprint penalty weight $\lambda_b = 1.0$, achieving Avg.~$S_{\mathrm{fea}} = 0.5942$ and 46.0\% rollout success. Each block varies one factor from this default baseline. Avg.~$S_{\mathrm{fea}}$ denotes the offline feasibility score evaluated without rollouts. ``—'' under Success Rate indicates settings where rollouts were omitted to conserve compute, while ``—'' under Avg.~$S_{\mathrm{fea}}$ indicates altered reward weights whose raw values lie on a different scale.}
  \label{tab:refinement_sensitivity}
  \renewcommand{\arraystretch}{1.08}
  \begin{tabular*}{\linewidth}{@{\extracolsep{\fill}}lccc@{}}
    \toprule
    Parameter Variation by Category & Avg.~$S_{\mathrm{fea}}\uparrow$ & Rel. step time (\%)$\downarrow$ & Success (\%, $n/N$)$\uparrow$ \\
    \midrule
    \multicolumn{4}{@{}l}{\textbf{1. Candidate budget per round ($N$, fixing $k=8$)}} \\
    \quad Default ($N = 32$) & 0.5942 & 100 & 46.0\% (115/250) \\
    \quad $N = 16$ & 0.5801 & $\approx 76$ & — \\
    \quad $N = 64$ & 0.6037 & $\approx 149$ & 39.2\% (98/250) \\
    \addlinespace[3pt]
    \multicolumn{4}{@{}l}{\textbf{2. Refinement rounds ($k$) and budget co-variation}} \\
    \quad Default ($k = 8$ rounds, with $N = 32$) & 0.5942 & 100 & 46.0\% (115/250) \\
    \quad $k = 4$ ($N = 32$) & 0.5381 & 100 & 33.2\% (83/250) \\
    \quad $k = 7$ ($N = 32$) & 0.5904 & 100 & — \\
    \quad $k = 6$ ($N = 64$) & 0.5872 & $\approx 149$ & \textbf{48.8\% (122/250)} \\
    \quad $k = 8$ ($N = 64$) & 0.6037 & $\approx 149$ & 39.2\% (98/250) \\
    \addlinespace[3pt]
    \multicolumn{4}{@{}l}{\textbf{3. Outer search radius (near radius fixed at 0.5\,m)}} \\
    \quad Default (2.0\,m) & 0.5942 & 100 & 46.0\% (115/250) \\
    \quad 1.0\,m & 0.5987 & 100 & — \\
    \quad 3.0\,m & 0.5960 & 100 & — \\
    \addlinespace[3pt]
    \multicolumn{4}{@{}l}{\textbf{4. Motion risk-to-dexterity weight ratio in $C_{\mathrm{motion}}$}} \\
    \quad Default (0.7 : 0.3, prioritizing IK risk) & 0.5942 & 100 & \textbf{46.0\% (115/250)} \\
    \quad 0.5 : 0.5 & — & 100 & 40.4\% (101/250) \\
    \addlinespace[3pt]
    \multicolumn{4}{@{}l}{\textbf{5. Base-footprint collision penalty weight ($\lambda_b$)}} \\
    \quad Default ($\lambda_b = 1.0$) & 0.5942 & 100 & \textbf{46.0\% (115/250)} \\
    \quad $\lambda_b = 2.0$ & — & 100 & 32.0\% (80/250) \\
    \bottomrule
  \end{tabular*}
\end{table}

\paragraph{Refinement rounds and progressive convergence.}
With $N=32$ candidates per round, stopping early at $k=4$ rounds leaves both offline feasibility ($0.5381$) and closed-loop success ($33.2\%$) under-converged. Extending refinement through $k=7$ ($0.5904$) and $k=8$ ($0.5942$) yields steady feasibility gains and improves rollout success by $+12.8\,\mathrm{pp}$ ($46.0\%$), confirming that iterative co-evolution of proposals and targets is essential.

\paragraph{Candidate budget and surrogate over-optimization.}
Increasing the per-round candidate budget from 16 to 32 and 64 raises per-step compute ($\approx 76\% \to 100\% \to \approx 149\%$) and drives higher offline $S_{\mathrm{fea}}$ scores ($0.5801 \to 0.5942 \to 0.6037$). Notably, $N=64$ reaches its highest downstream success early at $k=6$ rounds ($48.8\%$, $S_{\mathrm{fea}}=0.5872$), but drops to $39.2\%$ when pushed to $k=8$ rounds despite achieving the highest offline $S_{\mathrm{fea}}$ ($0.6037$). Because $S_{\mathrm{fea}}$ is an offline kinematic surrogate that does not explicitly model policy-specific visual observation preferences, overly aggressive sampling over many rounds can over-optimize extreme kinematic peaks that shift away from the downstream policy's preferred viewpoint distribution (unlike the diagnostic oracle in Sec.~4.2, which optimizes within $0.5\,\mathrm{m}$ of the demonstration origin). Overall, the default ($N=32, k=8$) provides a favorable trade-off between accuracy, training stability, and computational cost.

\paragraph{Search radius and reward-weight sensitivity.}
Varying the outer search radius across $1.0\,\mathrm{m}$, $2.0\,\mathrm{m}$, and $3.0\,\mathrm{m}$ yields nearly identical offline feasibility ($0.5942\text{--}0.5987$), indicating low sensitivity because Stage-I's semantic support ($\ge 0.05$) already restricts candidates to relevant floor zones. By contrast, reward weights strongly affect execution: shifting the risk-to-dexterity ratio from $0.7{:}0.3$ to $0.5{:}0.5$ lowers success to $40.4\%$, confirming that prioritizing singularity and IK-risk suppression ($C_{\mathrm{risk}}$) is critical. Doubling the base-footprint penalty ($\lambda_b = 2.0$) drops success to $32.0\%$, as excessive collision penalization pushes the base too far from fixtures and induces reachability failures.

\end{document}